\documentclass[letterpaper,11pt,conference,onecolumn]{ieeeconf}

\IEEEoverridecommandlockouts
\usepackage{graphicx}
\graphicspath{{./}}
\usepackage{amsmath,amssymb}
\makeatletter
\let\NAT@parse\undefined
\makeatother
\usepackage[authoryear,round]{natbib}
\setcitestyle{aysep={,},yysep={,},semicolon}

\usepackage{booktabs}
\usepackage{longtable}
\usepackage{pgfplots}
\pgfplotsset{compat=1.18}
\usepgfplotslibrary{groupplots}
\pgfplotsset{
  fallmeter axis/.style={grid=major, grid style={gray!18},
    tick label style={font={\normalfont\rmfamily\scriptsize}},
    title style={font={\normalfont\rmfamily\small}},
    label style={font={\normalfont\rmfamily\small}}, xmin=-15, xmax=0,
    xtick={-15,-10,-5,0}, scaled y ticks=false, clip=false},
  fallmeter normal/.style={green!55!black, mark=o, mark size=1.4pt, semithick},
  fallmeter event/.style={red!75!black, mark=*, mark size=1.4pt, semithick},
  fallmeter significance/.style={only marks, mark=none, forget plot,
    nodes near coords={$\ast$}, every node near coord/.append style={
      anchor=south, yshift=2pt, inner sep=1pt, font={\normalfont\rmfamily\small}, text=black}},
}
\newcommand{\fallmetergaitplot}{%
\begin{tikzpicture}
\begin{groupplot}[group style={group size=2 by 4, horizontal sep=1.0cm, vertical sep=1.35cm,
  xlabels at=edge bottom, xticklabels at=edge bottom},
  fallmeter axis, width=0.45\linewidth,height=0.145\textheight,
  xlabel={Window end relative to anchor (s)}]
\nextgroupplot[title={Gait speed (m/s)}]
\addplot[fallmeter normal] coordinates {(-15,0.6108) (-14,0.6108) (-13,0.6018) (-12,0.6014) (-11,0.5882) (-10,0.5846) (-9,0.5811) (-8,0.5611) (-7,0.5625) (-6,0.5723) (-5,0.5723) (-4,0.5680) (-3,0.5764) (-2,0.5757) (-1,0.5704) (0,0.5704)};
\addplot[fallmeter event] coordinates {(-15,0.5350) (-14,0.5330) (-13,0.5203) (-12,0.5171) (-11,0.5000) (-10,0.4631) (-9,0.3876) (-8,0.4038) (-7,0.4080) (-6,0.3980) (-5,0.3894) (-4,0.3929) (-3,0.4048) (-2,0.3930) (-1,0.3931) (0,0.3913)};
\addplot[fallmeter significance] coordinates {(-9,0.3876) (-8,0.4038) (-7,0.4080) (-6,0.3980) (-5,0.3894)
  (-4,0.3929) (-3,0.4048) (-2,0.3930) (-1,0.3931) (0,0.3913)};
\nextgroupplot[title={Step time (s)}]
\addplot[fallmeter normal] coordinates {(-15,0.8025) (-14,0.8536) (-13,0.8348) (-12,0.8373) (-11,0.8409) (-10,0.8563) (-9,0.8756) (-8,0.8762) (-7,0.8760) (-6,0.8774) (-5,0.8774) (-4,0.8799) (-3,0.8700) (-2,0.8558) (-1,0.8414) (0,0.8484)};
\addplot[fallmeter event] coordinates {(-15,0.8685) (-14,0.8516) (-13,0.8599) (-12,0.9039) (-11,1.0995) (-10,1.0599) (-9,1.0719) (-8,1.1106) (-7,1.1530) (-6,1.0904) (-5,1.0638) (-4,1.0572) (-3,1.1466) (-2,1.0675) (-1,1.0433) (0,1.0905)};
\nextgroupplot[title={Double support (s)}]
\addplot[fallmeter normal] coordinates {(-15,0.6555) (-14,0.7553) (-13,0.7718) (-12,0.7718) (-11,0.7483) (-10,0.7550) (-9,0.7559) (-8,0.8153) (-7,0.8082) (-6,0.7769) (-5,0.7907) (-4,0.8023) (-3,0.8023) (-2,0.7724) (-1,0.7916) (0,0.7713)};
\addplot[fallmeter event] coordinates {(-15,0.7737) (-14,0.7409) (-13,0.7770) (-12,0.7885) (-11,0.7782) (-10,0.8184) (-9,0.8074) (-8,0.9272) (-7,0.8901) (-6,0.9020) (-5,0.9329) (-4,0.9090) (-3,0.8933) (-2,0.8893) (-1,0.9126) (0,0.9317)};
\nextgroupplot[ymax=46,title={Step length CV (\%)}]
\addplot[fallmeter normal] coordinates {(-15,25.9824) (-14,27.2349) (-13,27.5922) (-12,30.0090) (-11,27.8979) (-10,27.7090) (-9,30.6014) (-8,30.7558) (-7,31.2139) (-6,31.8836) (-5,31.8836) (-4,31.4238) (-3,30.2834) (-2,30.0035) (-1,29.5068) (0,29.1650)};
\addplot[fallmeter event] coordinates {(-15,41.6395) (-14,35.8604) (-13,33.7354) (-12,34.0118) (-11,32.2563) (-10,34.4503) (-9,32.7876) (-8,34.1412) (-7,33.4288) (-6,30.7159) (-5,34.3321) (-4,33.4988) (-3,34.3149) (-2,35.3962) (-1,34.3681) (0,35.6739)};
\addplot[fallmeter significance] coordinates {(-15,41.6395)};
\nextgroupplot[title={Swing time CV (\%)}]
\addplot[fallmeter normal] coordinates {(-15,23.7827) (-14,24.0472) (-13,24.4754) (-12,24.8405) (-11,25.3306) (-10,24.3432) (-9,25.1874) (-8,25.0202) (-7,24.7698) (-6,24.6950) (-5,24.6950) (-4,23.8485) (-3,23.3049) (-2,24.4415) (-1,23.5601) (0,23.1449)};
\addplot[fallmeter event] coordinates {(-15,26.3472) (-14,24.1183) (-13,22.9793) (-12,27.4471) (-11,31.3602) (-10,34.7837) (-9,31.8662) (-8,29.9375) (-7,32.4164) (-6,28.8411) (-5,31.5317) (-4,33.2028) (-3,31.7361) (-2,31.9483) (-1,30.7192) (0,32.8474)};
\addplot[fallmeter significance] coordinates {(-4,33.2028) (-3,31.7361) (0,32.8474)};
\nextgroupplot[ymax=49,ytick={25,30,35,40,45},title={Step velocity CV (\%)}]
\addplot[fallmeter normal] coordinates {(-15,25.6835) (-14,25.8715) (-13,26.4047) (-12,30.0180) (-11,27.9914) (-10,27.9676) (-9,29.6808) (-8,29.8562) (-7,29.8859) (-6,29.5495) (-5,29.5495) (-4,28.9239) (-3,28.3361) (-2,28.5828) (-1,28.1760) (0,27.8943)};
\addplot[fallmeter event] coordinates {(-15,44.0794) (-14,38.8789) (-13,36.2288) (-12,36.7353) (-11,34.8014) (-10,35.6582) (-9,33.8000) (-8,36.7502) (-7,37.7626) (-6,33.1151) (-5,36.3485) (-4,33.6517) (-3,31.0924) (-2,30.8529) (-1,30.1745) (0,29.9529)};
\addplot[fallmeter significance] coordinates {(-15,44.0794)};
\nextgroupplot[ymax=59,ytick={20,30,40,50},title={Step time asymmetry (\%)}]
\addplot[fallmeter normal] coordinates {(-15,23.9221) (-14,23.3248) (-13,20.8361) (-12,17.0676) (-11,17.1969) (-10,15.1584) (-9,17.9474) (-8,16.6831) (-7,15.2854) (-6,19.3770) (-5,19.3770) (-4,21.2707) (-3,23.3171) (-2,24.6949) (-1,24.4508) (0,26.3926)};
\addplot[fallmeter event] coordinates {(-15,22.6019) (-14,24.0300) (-13,27.0849) (-12,34.0409) (-11,33.9875) (-10,31.3987) (-9,41.9492) (-8,42.1789) (-7,50.4974) (-6,46.1913) (-5,44.0275) (-4,46.2450) (-3,43.9499) (-2,38.8848) (-1,40.0109) (0,43.3152)};
\addplot[fallmeter significance] coordinates {(-12,34.0409) (-11,33.9875) (-10,31.3987) (-9,41.9492) (-8,42.1789)
  (-7,50.4974) (-6,46.1913) (-5,44.0275) (-4,46.2450)};
\nextgroupplot[ymax=54,title={Swing time asymmetry (\%)}]
\addplot[fallmeter normal] coordinates {(-15,15.9398) (-14,16.0450) (-13,15.6977) (-12,15.6800) (-11,16.8405) (-10,14.4699) (-9,14.0719) (-8,15.1454) (-7,15.0066) (-6,16.1276) (-5,16.1276) (-4,16.2624) (-3,16.0011) (-2,15.9284) (-1,14.7880) (0,14.4113)};
\addplot[fallmeter event] coordinates {(-15,20.6395) (-14,19.9860) (-13,22.7215) (-12,27.3340) (-11,41.5318) (-10,43.1819) (-9,45.9995) (-8,39.1626) (-7,46.0810) (-6,42.1784) (-5,43.5595) (-4,45.9400) (-3,42.7802) (-2,34.3496) (-1,32.1906) (0,32.8001)};
\addplot[fallmeter significance] coordinates {(-9,45.9995) (-7,46.0810) (-6,42.1784) (-5,43.5595) (-4,45.9400)};
\end{groupplot}
\end{tikzpicture}%
}
\newcommand{\fallmeterecgplot}{%
\begin{tikzpicture}
\begin{groupplot}[group style={group size=2 by 1,horizontal sep=0.95cm,
  ylabels at=edge left,yticklabels at=edge left},
  fallmeter axis,width=0.45\linewidth,height=0.24\textheight,
  xlabel={Window end relative to anchor (s)},ylabel={Mean (ms)},ymin=50,ymax=112]
\nextgroupplot[title={RMSSD}]
\addplot[fallmeter normal] coordinates {(-15,101.800) (-14,101.800) (-13,101.800) (-12,101.800) (-11,102.959) (-10,101.800) (-9,101.800) (-8,101.800) (-7,101.800) (-6,101.800) (-5,101.800) (-4,101.800) (-3,101.800) (-2,101.800) (-1,101.800) (0,102.959)};
\addplot[fallmeter event] coordinates {(-15,74.956) (-14,77.936) (-13,78.441) (-12,77.250) (-11,80.707) (-10,76.273) (-9,76.710) (-8,78.277) (-7,73.443) (-6,74.825) (-5,69.296) (-4,66.625) (-3,68.181) (-2,65.926) (-1,63.620) (0,67.147)};
\nextgroupplot[title={SDNN}]
\addplot[fallmeter normal] coordinates {(-15,88.983) (-14,88.983) (-13,88.983) (-12,88.983) (-11,88.983) (-10,88.983) (-9,88.983) (-8,88.983) (-7,88.983) (-6,88.983) (-5,88.983) (-4,88.983) (-3,88.983) (-2,88.983) (-1,88.983) (0,88.983)};
\addplot[fallmeter event] coordinates {(-15,63.363) (-14,63.551) (-13,64.835) (-12,65.285) (-11,64.699) (-10,60.229) (-9,61.914) (-8,61.813) (-7,62.408) (-6,64.100) (-5,64.258) (-4,63.925) (-3,65.453) (-2,62.634) (-1,65.125) (0,65.235)};
\end{groupplot}
\end{tikzpicture}%
}

\usepackage{multirow}
\usepackage{microtype}
\usepackage{xcolor}
\usepackage{colortbl}
\usepackage{tabularx}
\usepackage{xspace}
\usepackage{placeins}
\usepackage{needspace}
\usepackage{wrapfig}
\usepackage{url}
\usepackage[hidelinks]{hyperref}
\usepackage{tcolorbox}
\usepackage[scaled=0.95]{helvet}
\definecolor{templateTitleBackground}{HTML}{F0EAF7}
\definecolor{templateLink}{HTML}{7952B3}
\hypersetup{colorlinks=true,citecolor=templateLink,linkcolor=templateLink,urlcolor=templateLink}
\AtBeginDocument{%
  \NewCommandCopy{\templateOriginalCite}{\citep}
  \RenewDocumentCommand{\cite}{o m}{%
    \IfNoValueTF{#1}
      {{\color{templateLink}\templateOriginalCite{#2}}}
      {{\color{templateLink}\templateOriginalCite[#1]{#2}}}}}

\definecolor{algcommentblue}{RGB}{0,125,155}
\newcounter{algorithm}
\newcounter{algline}

\renewcommand{\thesection}{\arabic{section}}
\renewcommand{\thesubsection}{\thesection.\arabic{subsection}}

\newcommand{\papertitle}{Predicting falls and near falls with wearable IMU and ECG in parkinson}
\title{\papertitle}

\newcommand{\manuscriptfigure}[2]{%
  \IfFileExists{#1}{%
    \includegraphics[width=\linewidth,height=0.54\textheight,keepaspectratio]{#1}%
  }{%
    {\color{black!5}\rule{\linewidth}{#2}}%
  }%
}

\begin{document}
\raggedbottom
\pagestyle{plain}

\begin{tcolorbox}[colback=templateTitleBackground,colframe=templateTitleBackground,
  boxrule=0pt,arc=10pt,left=14pt,right=14pt,top=14pt,bottom=12pt,
  before skip=0pt,after skip=14pt]
  {\sffamily\bfseries\fontsize{20}{23}\selectfont\papertitle\par}
  \vspace{8pt}
  {\sffamily\bfseries\fontsize{10}{13}\selectfont\raggedright
    Muqing Jian\textsuperscript{1}, Wenbo Ding\textsuperscript{2},
    Xusheng Zhu\textsuperscript{3}, Nahid Olfati\textsuperscript{4},
    Fahimeh Akhoundi\textsuperscript{4},\\
    Enqiao Lu\textsuperscript{5}, Michael Skipworth\textsuperscript{4},
    Irene Litvan\textsuperscript{4,*}, Tzyy-Ping Jung\textsuperscript{6,*}\par}
  \vspace{5pt}
  {\fontsize{10}{12}\selectfont\raggedright
    \textsuperscript{1}Department of Electrical and Computer Engineering, Rice University, Houston, TX, USA\par
    \textsuperscript{2}School of Medicine, The Chinese University of Hong Kong, Shenzhen, China\par
    \textsuperscript{3}Department of Computer Science and Engineering, University of California San Diego, La Jolla, CA, USA\par
    \textsuperscript{4}Department of Neurosciences, University of California San Diego, La Jolla, CA, USA\par
    \textsuperscript{5}School of Data Science, The Chinese University of Hong Kong, Shenzhen, China\par
    \textsuperscript{6}Swartz Center for Computational Neuroscience, University of California San Diego, La Jolla, CA, USA\par}
  \vspace{12pt}
  {\fontsize{10.5}{13}\selectfont\textbf{Abstract.}%
  Falls are a major cause of injury in people with Parkinson disease(PwP), yet nowadays wearable systems mostly detect falls when they happen or estimate long-term risk of falls in Parkinson. This brings out the application of real time predictive fall alert equipments and algorithm. In this paper, we use shoe-mounted inertial measurement units (IMUs) and chest-worn electrocardiography (ECG) signals to achieve proactive fall warning several seconds in advance for Parkinson's disease patients, and evaluate the contribution of each modality. We use the frozen-weight foundation models NormWear and ECGFounder to extract risk scores for the two modalities respectively, combine them through fixed or ECG-quality-adaptive weighting, and evaluate using leave-one-participant-out validation. At a longer lead time (25 s), using foot kinematic features alone achieves the best discrimination (AUROC 0.748); whereas at a shorter lead time (5 s) paired with a longer history window (30 s), ECG autonomic changes provide complementary information, enabling IMU-ECG fusion (AUROC 0.725) to surpass either single modality. These findings suggest that portable devices could provide fall alerts several seconds in advance for PwP and inform the development of lightweight wearable systems for active fall prevention.

    \par}
  \vspace{7pt}
  {\normalfont\rmfamily\fontsize{10}{13}\selectfont\raggedright
    \textsuperscript{*}Corresponding authors: Irene Litvan, Tzyy-Ping Jung\par}
\end{tcolorbox}

\section{Introduction}
Parkinson’s disease (PD) is a neurodegenerative disease that affects a wide population. It is estimated that in 2021, the global number of Parkinson’s disease patients reached 11.77 million \citep{Li_2025}. As the disease progresses, symptoms such as bradykinesia, rigidity, and postural and gait disturbances gradually intensify, weakening patients’ ability to move normally (\citeauthor{WHO2023ParkinsonDisease} [WHO], \citeyear{WHO2023ParkinsonDisease}). Falls are a high-frequency risk faced by Parkinson’s disease patients and severely affect the safety of patients during daily walking and postural transitions. A pooled analysis including 6 prospective studies with a total of 473 PD patients showed that about 46\% of patients experienced at least one fall within 3 months \citep{Pickering_2007}. Falls may not only cause serious injuries such as fractures, but also trigger fear of falling, which will further restrict patients’ daily activities and social participation \citep{Castro_2022,Rider_2022}.

Falls in PwP are clinically multifactorial. Beyond motor deficits such as postural instability and freezing of gait (FOG), non-motor mechanisms including cardiovascular autonomic dysfunction \citep{Romagnolo_2018}, cardiac arrhythmias \citep{Nzeako_2025}, orthostatic hypotension \citep{Virmani_2025,Kamo_2026}, and impaired cognitive-attentional control \citep{Camicioli_2023} frequently precipitate fall events. Therefore, IMU, ECG, EEG, and vital-sign signals may all contain information indicative of pre-fall characteristics in people with Parkinson’s disease. Among these modalities, IMU and ECG are particularly well-suited for unobtrusive daily monitoring, as they offer an optimal balance between physiological relevance and portability.

IMUs have been widely used in PD fall-related research. Existing studies mainly focus on predicting the probability of falling in the coming months based on using IMU data \citep{Bradley_2025,Ullrich_2023,Shah_2023}. However, the models can only predict long-term risk rather than perform real-time prediction of an impending fall, therefore limiting their practical application value. In real-time fall warning research, existing studies can be mainly divided into two categories according to the time stage at which the warning occurs. One category detects whether the subject’s body has already experienced obvious imbalance but has not yet impacted the ground \citep{Kim_2026,Wang_2023,Lee_2015}. The second category attempts to issue a warning before the subject’s body shows obvious imbalance \citep{Yang_2013,Chakraborty_2026}. These real-time fall studies have two major clinical limitations. First, these studies rely on healthy individuals to conduct simulated fall experiments \citep{Kim_2026}, and neither the datasets nor the models can fully capture the unique imbalance dynamic characteristics of PD patients caused by bradykinesia and impaired postural reflexes. Therefore, these models cannot be directly applied to fall warning for Parkinson’s patients. Second, although a warning lead time of several hundred milliseconds is sufficient to trigger passive protective devices such as wearable airbags \citep{Jung_2020}, the protection range of these passive protections often does not include the face, head, wrists, and elbows, and falls can still cause serious consequences. Because Parkinson’s patients have impaired movement, a time window of several hundred milliseconds is often not enough for them to autonomously adjust their body to recover balance, so active fall intervention for PD patients cannot be achieved.

In multi-second pre-fall prediction tasks, electrocardiography (ECG) is expected to provide an important physiological information supplement to IMU signals. Prospective cohort studies have confirmed that cardiovascular autonomic dysfunction, which is very common in PD patients, is closely related to patients’ subsequent fall risk \citep{Romagnolo_2018}. More importantly, in studies on freezing of gait (FOG) in PD patients, authors found that heart rate exhibits abnormal changes before freezing of gait. Specifically, 2–3 s before freezing of gait occurs, the patient’s heart rate shows a slight increase, whereas this phenomenon does not occur during voluntary walking stops \citep{Maidan_2010,Economou_2021}. This finding suggests that cardiac electrical activity may contain early warning information that appears earlier than obvious postural instability. However, existing fall-related studies that incorporate ECG information only have two types of research objectives: arrhythmia classification \citep{Thirugnanam_2020} or posture-related risk assessment \citep{Iakovakis_2016}. Therefore, currently no paper has studied the predictive performance of ECG signals before a real single fall event occurs, nor has any examined whether joint modeling of ECG and IMU signals can improve prediction accuracy.

In summary, current real-time fall prediction research for PD patients still has two core gaps. First, for real PD patients, there is not yet a study using IMUs to perform real-time prediction several seconds before a single accidental fall occurs. Second, within a multi-second warning window, the independent predictive ability of ECG and the accuracy gain after fusing it with IMU still lack direct verification based on real datasets.

\begin{figure}[htbp]
  \centering
  \includegraphics[width=\linewidth,height=0.72\textheight,keepaspectratio]{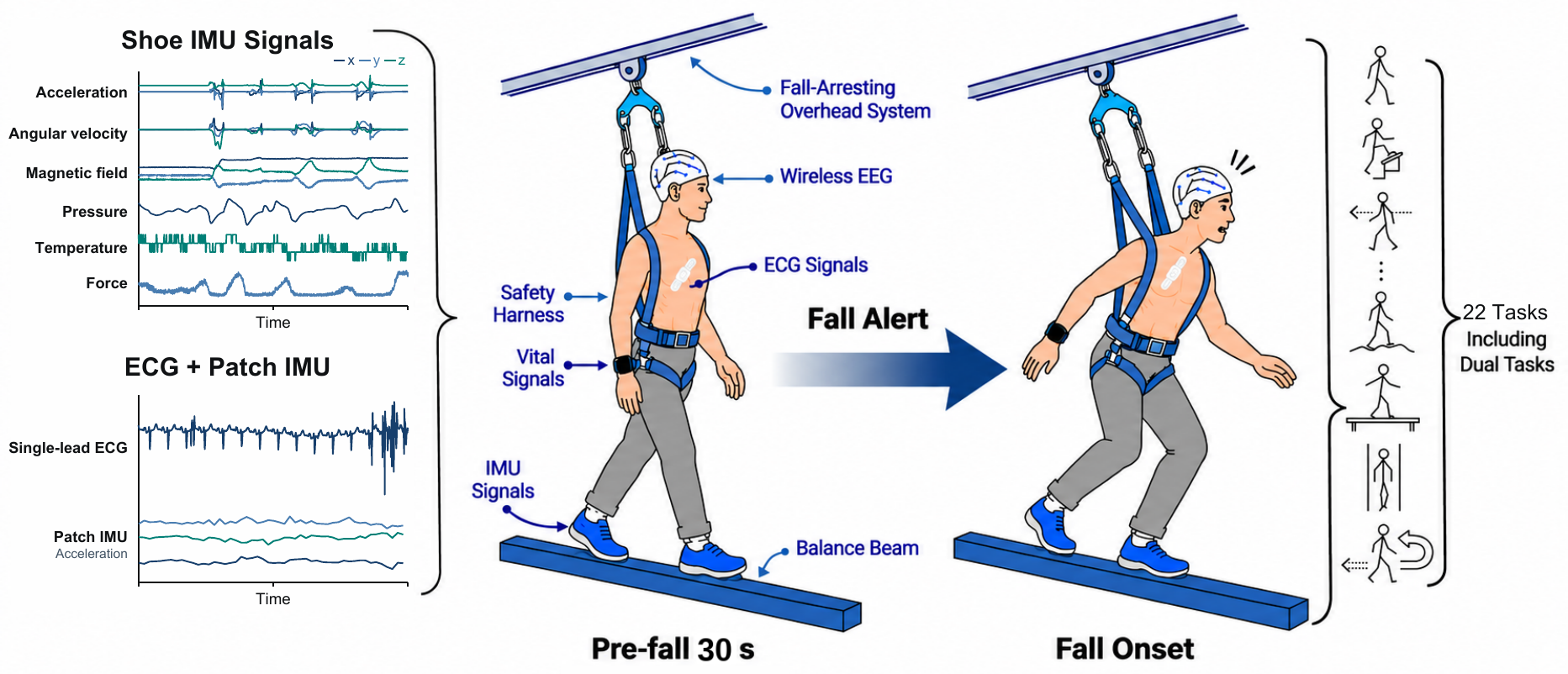}
  \caption{Study overview. People with parkinson performed gait- and balance-challenging tasks, while wearing shoe-mounted inertial measurement units (IMUs), a chest-worn electrocardiography (ECG) patch, and a safety harness attached to an overhead fall-arrest system. Falls and near falls therefore occurred naturally, without external perturbation. We ask whether wearable IMU and ECG signals in the seconds before fall onset (e.g., the last 30 s) carry information that could trigger an alert before the fall.}
  \label{fig:system}
\end{figure}

To fill the above gaps, this study designed a standardized walking task of increasing difficulty and collected a dataset containing natural fall events of PD patients and corresponding physiological signals including IMU, ECG, EEG, Vital signals. Based on this dataset, we proposed a single-fall prediction framework fusing dual-foot IMU and ECG signals, successfully advancing the warning window to 25 s before the fall. The overall research framework and sensor configuration are shown in Figure~\ref{fig:system} (the analysis of EEG and vital signals in the figure is reported separately). In addition, we also explored whether the information complementarity brought by joint modeling of IMU and ECG can bring multimodal gain to prediction accuracy. This study fills the gap in multi-second real-time fall warning for real PD patients, leaving sufficient response time for patients from receiving audiovisual cues to making active postural adjustments. Moreover, because both smart shoes and a lightweight chest patch are unobtrusive and easy to wear, this sensor configuration minimizes wearing burden and promotes long-term patient adherence in everyday life. At the same time, the research results also provide a direct basis for sensor selection and clinical translation of next-generation lightweight, active-intervention fall prevention systems.

\section{Methods}

\subsection{Participants and experimental protocol}

The wearable analyses used recordings from people with parkinson who completed the
same gait and balance protocol. The IMU-only benchmark used 42 matched event--control
pairs from six participants (five with PD and one with progressive supranuclear palsy,
PSP). The ECG-only benchmark used 58 pairs from seven participants (six PD and one PSP).
The shared IMU--ECG cohort contained 35 pairs from five participants (four PD and one
PSP). The matched events comprised 32 near falls and three falls. The study was approved
by an institutional review board, and all participants gave written informed consent.

Participants were recruited from a movement disorders clinic as part of a larger study on falls
in parkinsonian disorders. The recruitment protocol screened for PD using Movement Disorder
Society criteria \citep{Postuma_2015_MDS}. The analysis cohorts above use diagnoses recorded in the
study registry. Eligibility specified age over 50 years, a history of falls or near falls, Hoehn and
Yahr stage 3 or 4, and the ability to walk unaided. Participants also had a history of freezing,
orthostatic hypotension, or balance impairment. We excluded people who routinely
took dopaminergic medications other than levodopa or had undergone surgery for PD, people with
dementia, and people with a recent stroke, another gait disorder (orthopedic, neuropathic, visual or
vestibular) or an unstable medical condition.

Participants wore a safety harness attached to an overhead fall-arrest system
(Fig.~\ref{fig:system}) and performed a standardized battery of gait and balance tasks at a
neurorehabilitation center, guided by trained physical therapists. The tasks were designed to
challenge balance and postural stability, to provoke freezing, and to add cognitive load, vestibular
stimulation or reduced visual input. They included forward and backward walking,
180\ensuremath{^{\circ}} and repeated 360\ensuremath{^{\circ}} turns, changes of gait speed, walking
between and stepping over obstacles, walking with horizontal or vertical head turns, and walking
over uneven surfaces, on a balance beam and through a narrow space. Several tasks were combined with
a category-fluency dual task, in which participants named, for example, animals or countries while
walking. Each task was performed for two laps (four on the balance beam). If fewer than five falls
had occurred, participants performed additional variants such as balance-beam walking with head
turns or a dual task, tandem gait and pivot turns. The harness only arrested the descent and applied
no perturbation, so all falls and near falls arose during the tasks themselves. A physical therapist
stood close to the participant throughout, and a physician or nurse monitored safety. The harness
tasks were video recorded.

Clinicians identified falls and near falls from the task recordings and logged their
onsets. We used same-visit event--control pairs from the matching ledgers. Eligible
control anchors occurred outside rest and at least 10~s from an event anchor. Matching
applied to the anchors, and longer control histories could extend beyond confirmed
walking bouts. The single-modality sweeps applied coverage requirements separately.
The comparisons in Table~\ref{tab:fallmeter-adaptive-main} used the same 35 pairs
with both signals available throughout the timing grid, and the same outer
participant holdouts for all models.

\subsection{Data acquisition}

We recorded foot motion with a pair of NUSHU smart shoes (Magnes AG), each equipped with an
inertial measurement unit (IMU). The raw exports contained separate timestamped recordings for
the left and right shoes, with 14 numeric channels per shoe. These comprised three axes each of
acceleration, angular velocity, and magnetic field, plus pressure, temperature, force, vibration, and activity. During data collection, we disabled
the optional NUSHU exercise modes and haptic feedback. The nominal sampling rate was 100~Hz.

We recorded electrocardiography (ECG) with a chest-worn Vivalink patch. The patch recorded one
ECG waveform channel (single-lead) at 128~Hz and acceleration along three axes at 5~Hz.
Each one-second record included an electrode contact indicator.

We matched the annotated event times to the corresponding device recordings using local session
time. When ECG recordings required a clock correction, we retrospectively estimated a
fixed offset by maximizing the correlation between recording-level activity traces from the
patch accelerometer and the left shoe. Each trace measured the standard deviation of acceleration magnitude within each second.
We applied the offset to the ECG timestamps before extracting event-aligned windows.


The single-lead ECG gave one voltage sample per time step. For example, a 30-s window contained
3,840 samples at the patch's native 128~Hz rate. For ECGFounder, we divided the window into
10-s clips and used a 5-s clip for any remaining 5~s. After resampling to 500~Hz, filtering, and
standardization, each clip contained one channel with 5,000 or 2,500 time samples, respectively.
We averaged the 1,024-dimensional clip embeddings to obtain one vector per window. The
ECGFounder plus patch activity variant appended the mean, standard deviation, and maximum of
the per-second patch activity trace described above, yielding 1,027 features per window.

\subsection{Preprocessing}

\paragraph{IMU preprocessing.}
First, we converted Unix timestamps to local time in San Diego, where the data were recorded.
Second, we resampled the IMU data to 100~Hz and aligned the left and right shoes at the
same start timestamp. Third, we applied a fourth-order 20~Hz Butterworth low-pass filter,
converted gyroscope units from rad/s to deg/s, and transformed the signals to the foot-body
frame for gait reconstruction. Last, we segmented strides with Barth dynamic time warping,
identified gait events with Rampp event detection, and reconstructed stride trajectories
for the spatial features. We retained complete gait cycles within each analysis window.

\paragraph{ECG preprocessing.}
For ECGFounder, we first upsampled the ECG from 128~Hz to 500~Hz using polyphase resampling.
We then applied a 50~Hz notch filter and a 0.67--40~Hz Butterworth band-pass filter to reduce
power-line noise, slow baseline drift, and high-frequency noise. At each sample, we took the
median over a centered 201-sample window (about 0.4~s) as the local baseline. We then subtracted
the local baseline from the ECG value at the same sample.
\[
x_{\mathrm{corrected}}[i] = x_{\mathrm{ECG}}[i] - x_{\mathrm{baseline}}[i].
\]
Finally, we applied Z-score normalization to each clip using its own mean and standard deviation,
computed across all 2,500 samples in a 5-s clip or all 5,000 samples in a 10-s clip. For
the filtered sample $x_i$, we used
\begin{equation}
z_i=\frac{x_i-\mu}{\max(\sigma,10^{-8})},\quad
\mu=\frac{1}{N}\sum_{i=1}^{N}x_i,\quad
\sigma=\sqrt{\frac{1}{N}\sum_{i=1}^{N}(x_i-\mu)^2}.
\end{equation}
NormWear uses the same normalization independently for each IMU channel within a 5-s tile.

For the earlier feature-based ECG machine-learning benchmark and the descriptive HRV analysis,
we upsampled the ECG from 128~Hz to 512~Hz before extracting cardiac features. For the classical
models in the matched ECG-only and fusion benchmarks, we extracted the three cardiac features
at the original 128~Hz sampling rate.

\subsection{Descriptive IMU and ECG analysis}
\label{sec:wearable-observations}

The gait measures describe walking pace, variability and bilateral asymmetry, which
have been associated with falls in Parkinson's disease
(\href{https://doi.org/10.1002/mds.26742}{Lord et al., 2016},
\href{https://doi.org/10.1002/mds.23282}{Cole et al., 2010}). For the IMU trajectories in
Fig.~\ref{fig:fallmeter-gait-curves}, we slid a 20-s window in 1-s steps, with its endpoint
moving from 15~s before each fall or near fall to the event anchor. Each control used a fixed
20-s window centered on its normal-gait anchor. We calculated paired means at each offset
using pairs with a valid value in both windows for the feature under study. We used two-sided
paired $t$-tests at each offset for each gait measure. Figure~\ref{fig:fallmeter-gait-curves}
marks comparisons with unadjusted $p<0.05$.

For the ECG trajectories in Fig.~\ref{fig:fallmeter-ecg-hrv}, we used two time-domain measures
of normal-to-normal (NN) intervals to characterize cardiac timing. The root mean square of successive NN interval
differences (RMSSD) summarizes beat-to-beat variation. The sample standard deviation of NN
intervals (SDNN) summarizes dispersion across the window \cite{TaskForce_1996}. Both have
been used with 1-min standing ECGs to study freezing-of-gait predisposition in Parkinson's
disease \cite{Heimler_2023}.

In resting recordings, RMSSD agreed more closely with longer reference measurements than
SDNN did at brief durations \cite{Munoz_2015}. We used a 60-s history for RMSSD to keep the
summary close to the event and a 90-s history for SDNN to include more intervals in the
estimate. These durations define our exploratory comparison during gait. Agreement with
longer HRV recordings depends on activity state \cite{Kim_2021_HRV}. We used the same
event endpoints as for the IMU trajectories, and each control window was centered on the
normal-gait annotation and matched in duration. After ECG cleaning and beat-artifact
correction, we retained intervals of 300--2,000~ms, required interval coverage of at least
90\%, and used adjacent valid intervals for RMSSD. We used participant-block resampling for
the pointwise intervals around the paired differences.

\textbf{Per-event gait measures and paired effects.}
We first measured individual gait events within each window. For stride $j$, let $r_j$ and
$h_j$ denote successive initial contacts of the same foot, $o_j$ the intervening toe-off,
and $\ell_j$ the reconstructed stride displacement. The per-cycle gait speed and swing
time are
\begin{equation}
v_j=\frac{\ell_j}{h_j-r_j},\qquad T_{\mathrm{swing},j}=h_j-o_j.
\end{equation}
For consecutive alternating contacts at $t_j$ and $t_{j+1}$, step time is
$T_{\mathrm{step},j}=t_{j+1}-t_j$. Double support sums the parts of a stance interval
that overlap a contralateral stance. We retained complete gait cycles and summarized
the event-level observations once per window. For variability we used
$\mathrm{CV}=100\,\mathrm{SD}_{0}(x)/\bar{x}$, where $\mathrm{SD}_{0}$ uses the number of
observations as the denominator. For step and swing asymmetry we used
$100|\log(\bar{x}_L/\bar{x}_R)|$.

For each feature and timing setting, we kept pairs with a valid value in both windows.
With $x_{i,\mathrm{event}}$ and $x_{i,\mathrm{control}}$ denoting the window summaries for
pair $i$, we calculated the paired difference and Cohen's $d_z$ as
\begin{equation}
D_i=x_{i,\mathrm{event}}-x_{i,\mathrm{control}},\qquad
d_z=\frac{\bar D}{\sqrt{\sum_{i=1}^{n}(D_i-\bar D)^2/(n-1)}}.
\end{equation}
We drew 2,000 bootstrap samples by resampling participants and retaining all of each
selected participant's complete pairs. We report pointwise 95\% percentile intervals.
We report the exploratory 5-, 10-, and 30-s feature comparison at a fixed 5-s lead
in the supplementary analyses.

\subsection{Timing and single-modality prediction}
\label{sec:wearable-methods}

\textbf{Prediction windows.}
We distinguished window duration $W$ from the nominal warning lead $H$, the gap from
the input endpoint to the event or matched control anchor. For an anchor at $t$, the
wearable input covered $[t-H-W,t-H)$ after clock alignment.
Both single-modality sweeps used all 30 combinations of $W\in\{5,15,30,60,90\}$~s
and $H\in\{5,10,15,20,25,30\}$~s. Each sweep kept its own coverage-eligible pairs fixed
across settings. The IMU sampling grid was 100~Hz. When interpolation at the right boundary
required a sample at or after the cutoff,
we extended the last pre-cutoff sample instead. We recomputed the affected gait values
within the corrected input windows.

\textbf{Classical inputs.}
We compared four shoe representations. \emph{Raw-26} used acceleration, angular velocity and
magnetic-field axes and the four scalar streams \texttt{p}, \texttt{T}, \texttt{f} and
\texttt{vibration} from each shoe, excluding \texttt{activity}. Each window was vectorized
in channel order and then time order, giving $26\times100W$ input values. \emph{Raw-26 + gait}
appended eight window-level summaries of the two shoes: gait speed, step time, double support
time, stride-based proxies for step-length and step-velocity variability, swing-time variability,
and step- and swing-time asymmetry. We computed these summaries using within-window stride
segmentation and gait-event reconstruction. \emph{Compact-12} used the root mean square,
interquartile range and 95th percentile of acceleration and angular-velocity magnitudes on
each foot. \emph{Full-174} used time-domain, spectral and bilateral summaries from all
28 exported shoe streams, including \texttt{activity}.

The ECG timing sweep used three cardiac features at 128~Hz: heart rate derived from the
median R--R interval, mean R--R interval, and R--R interval standard deviation.

\textbf{Classifiers and evaluation.}
Each IMU representation was evaluated with class-balanced $L_2$ logistic regression ($C=0.5$),
an RBF support vector machine (SVM) with balanced class weights ($C=1$, scale-based kernel
bandwidth), and a random forest (300 trees, maximum depth six, at least three samples per
leaf, class weights balanced within each tree's subsample). We retained windows with missing gait
values. Median imputation and removal of all-missing columns were fitted within the training fold.
Logistic regression and SVM also used training-fold standardization. Within a cohort,
all models used identical leave-one-participant-out folds. We pooled held-out scores to compute
the area under the receiver operating characteristic curve (AUROC) and average precision (AP),
which weights precision by successive gains in recall at the matched benchmark's
1:1 event-to-control ratio. We used a score threshold of 0.5 for balanced accuracy
and positive-class $F_1$. For the IMU SVM this is equivalent to a zero
decision-margin threshold after a logistic score transform. We calculated
descriptive 95\% intervals from 2,000 paired participant-block resamples of the
held-out scores with the fitted models held fixed.

The ECG-only benchmark evaluated the same three classifier families on the three cardiac
features, along with a decision tree (depth three, at least four samples per leaf) and
XGBoost (100 trees, maximum depth two, learning rate 0.05, minimum child weight four).
The frozen ECGFounder embeddings were evaluated with an $L_2$ logistic regression head.

\subsection{IMU and ECG score fusion}
\label{sec:adaptive-foundation}

We used frozen NormWear \citep{Luo_2026_NormWear} for shoe IMU signals and frozen
ECGFounder \citep{Li_2025_ECGFounder} for single-lead ECG. We averaged the embeddings
within each input window to obtain 768 IMU features and 1,024 ECG features.
Each branch score is the positive-class probability from a separate class-balanced
$L_2$ logistic regression classifier ($C=0.5$) with training-fold standardization.
All methods in Table~\ref{tab:fallmeter-adaptive-main} used the same 35 event--control
pairs from five participants, sharing the outer training and test participants
in each fold. The separate feature-based pilot trained the branches on
modality-specific pools and used common held-out pairs for scoring
(Table~\ref{tab:fallmeter-adaptive}).

\textbf{Single-modality scores and fusion weights.}
IMU only (NormWear) and ECG only (ECGFounder) return their respective branch scores.
The standard fixed and adaptive rules reuse the IMU score $s_{\mathrm{IMU}}$ and
ECG score $s_{\mathrm{ECG}}$ from the same window, with ECG weight $w$,
\begin{equation}
s=(1-w)s_{\mathrm{IMU}}+w s_{\mathrm{ECG}}.
\end{equation}
Equal-weight fusion (50/50) sets $w=0.5$, and fixed-weight fusion (80/20) sets $w=0.2$.
Training-fitted fixed-weight fusion learns one ECG weight and applies it to all test
windows in that fold. ECG quality-adaptive fusion uses $w=\alpha q$ and adjusts the
learned ECG weight $\alpha$ using the detector-agreement score $q$ as a proxy for
ECG waveform quality in each window.

We computed $q$ from native-rate ECG samples before the prediction cutoff. It is the
fraction of samples in intervals for which the NeuroKit and UNSW QRS detectors agreed
on both endpoints within 50~ms and detected no extra secondary beat between them. We set
$q=0$ when quality could not be estimated or fewer than two usable R--R intervals were
available. At $q=0$, ECG quality-adaptive fusion returns the IMU score.

For each learned rule, timing, and outer fold, we fitted one $\alpha\in[0,1]$ by
minimizing binary log loss on paired scores from inner participant holdouts.
Training-fitted fixed-weight fusion used $w=\alpha$ in this fit, and ECG quality-adaptive
fusion used $w=\alpha q$. We refitted the classifiers on the outer training participants
and applied the learned rules to the held-out participant. All 30 timings used the same
outer test pairs.

\textbf{Equal-weight fusion with handcrafted IMU features.}
We combined NormWear and Full-174, then trained the IMU classifier on the resulting
942 features. We averaged its score with the same
ECGFounder classifier score used by equal-weight fusion (50/50).

\textbf{Handcrafted-feature equal-weight fusion.}
The IMU classifier used Full-174, and the ECG classifier used the three cardiac
features defined above. We fitted the same classifier type separately to each modality
within each training fold and averaged the two scores. We evaluated $L_2$ logistic
regression, an RBF SVM, a decision tree, and a random forest under the current IMU
cutoff rule. The historical XGBoost result used the same held-out pairs and folds with
the earlier IMU interpolation rule at the prediction cutoff.

\begin{figure}[!htbp]
\centering
\includegraphics[width=\linewidth]{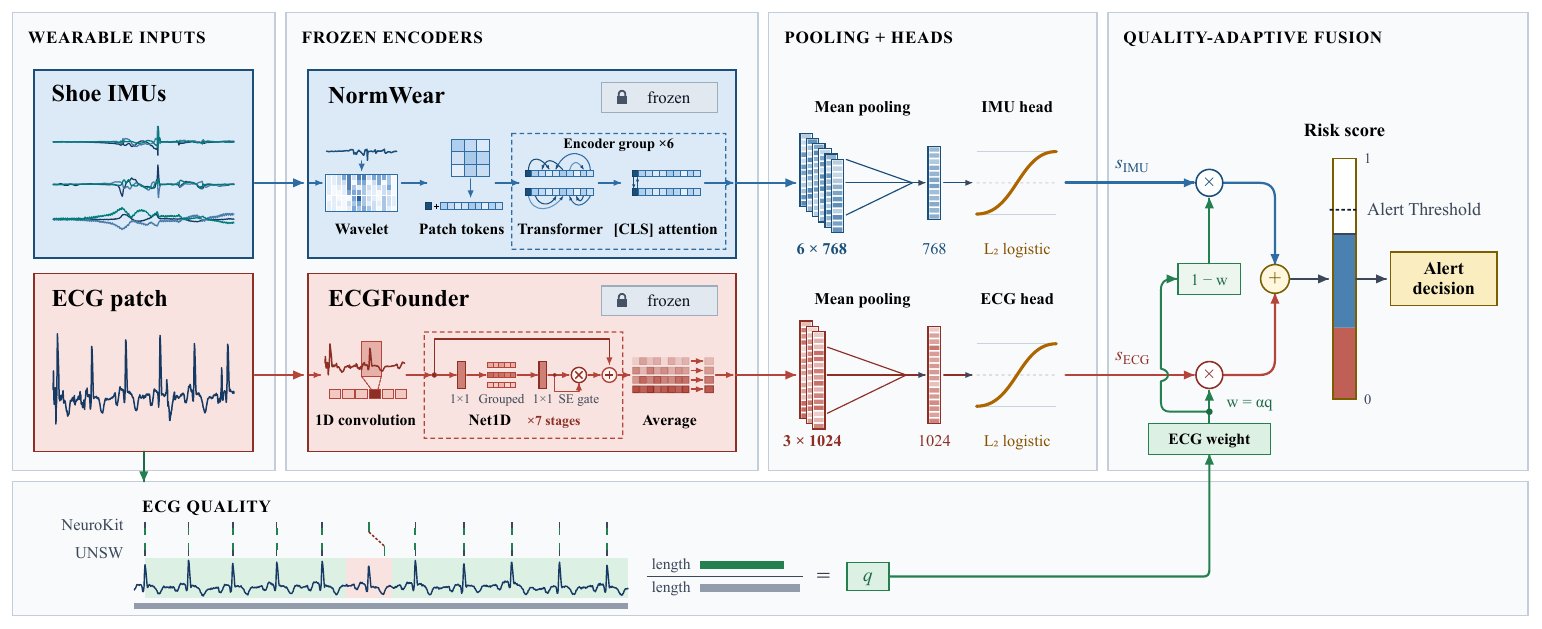}
\caption{Quality adaptive IMU--ECG fusion pipeline. Within each input window, shoe IMU tiles and single-lead ECG clips are encoded by frozen NormWear and ECGFounder models, mean-pooled, and scored by separate $L_2$ logistic regression heads. A pre-cutoff quality gate estimates ECG waveform quality $q$ via QRS detector agreement. This quality score scales a learned coefficient $\alpha$ to adaptively combine the IMU and ECG branch scores into a final fall-risk score.}
\label{fig:fallmeter-adaptive-model}
\end{figure}

\subsection{Input and signal ablations}
The four IMU representations and the standalone tests that appended handcrafted features
to NormWear used the IMU-only cohort. To estimate the contribution of individual shoe
signals, we evaluated a separate NormWear model with 24 waveform channels and eight gait
summaries at a 30-s history and 5- or 10-s leads. We zeroed one left--right waveform group before encoding, or
one gait feature at the head, and refitted the logistic head on each participant training
fold. We report the complete-input AUROC minus the ablated AUROC on the same held-out
windows. The supplementary permutation comparison shuffles each feature group
within held-out participants with the fitted Raw-26 + gait logistic head fixed.
Section~\ref{sec:sensitivity} also compares the fused scores by recording day at the
30-s history and 5-s lead. We grouped the existing out-of-fold predictions by day and
computed the metrics on those groups.
\FloatBarrier

\section{Results}
\subsection{IMU and ECG observations}
\begin{figure}[!htbp]
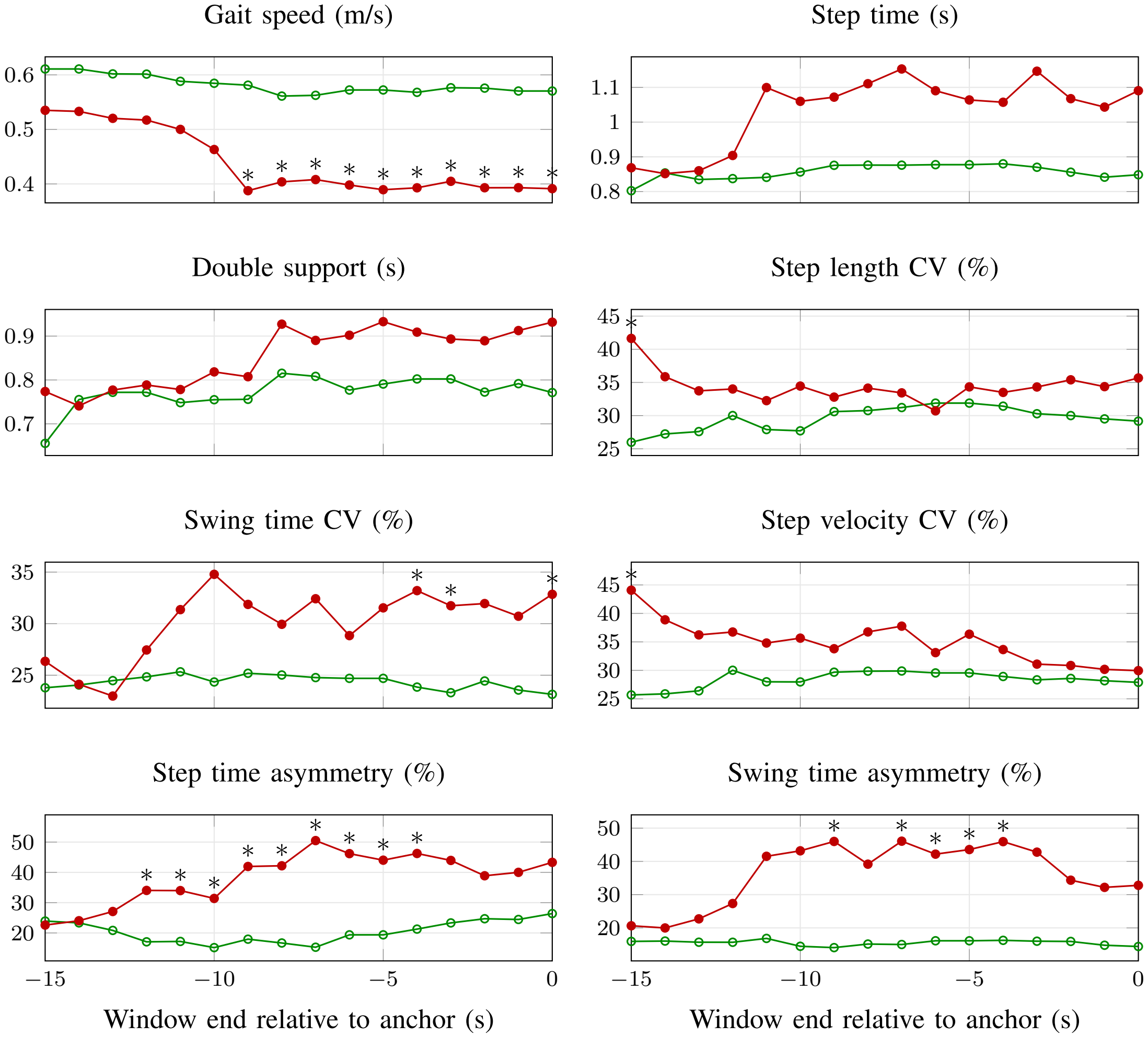

\centering
\fallmetergaitplot
\caption{Paired means of eight gait descriptors. Event windows ended at the displayed
offset. The control window for each pair was centered on its normal-gait anchor.
Green open markers show controls, and red solid markers show event windows.
Across offsets, the numbers of contributing pairs were 18--36 for gait speed,
15--29 for step time, 11--19 for double support, and 16--33 each for step length CV,
swing time CV, and step velocity CV. Counts ranged from 15--27 for step time asymmetry
and 16--29 for swing time asymmetry. CV denotes coefficient of variation.
Asterisks mark unadjusted $p<0.05$ from exploratory two-sided
paired $t$-tests on complete event--control pairs at each of the 16 offsets for each
descriptor. The 128 tests treat pairs from the same participant as independent.}
\label{fig:fallmeter-gait-curves}
\end{figure}

\paragraph{IMU gait trajectories}
The event windows showed slower walking and greater left--right timing asymmetry
than the matched control windows (Fig.~\ref{fig:fallmeter-gait-curves}). Mean gait
speed was lower at every endpoint. The gap widened from $0.076$~m/s at $-15$~s
(18 pairs) to $0.193$~m/s at $-9$~s (24 pairs, unadjusted $p=0.014$). At $-10$~s,
mean step-time asymmetry was $31.4\%$ versus $15.2\%$ (17 pairs, unadjusted $p=0.018$),
and mean swing-time asymmetry was $43.2\%$ versus $14.5\%$ (18 pairs, unadjusted
$p=0.054$). At the event anchor, the event windows also had longer mean step times
($1.09$ versus $0.85$~s, 29 pairs) and double-support times ($0.93$ versus $0.77$~s,
19 pairs).

The trajectories suggest that walking pace and bilateral gait timing change near
the event. The contributing pairs varied across endpoints and measures, and
consecutive windows shared 19~s of data. The pointwise tests are exploratory and
use repeated pairs from the same participants.

\FloatBarrier

\begin{figure}[!htbp]
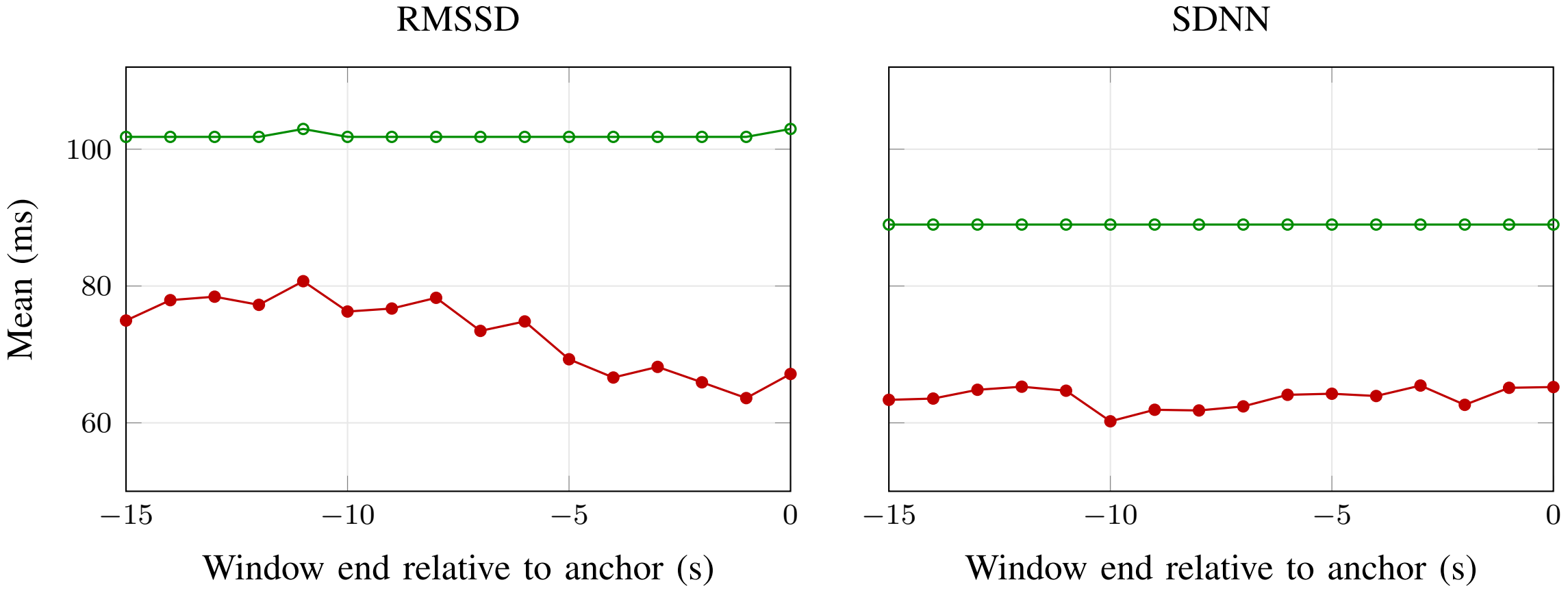

\centering
\fallmeterecgplot
\caption{Heart-rate variability in matched ECG event and control windows. RMSSD used
60-s windows (51--52 contributing pairs across offsets) and SDNN used 90-s windows
(50 pairs). Green open
markers show centered controls. Red solid markers show event windows that end at the labeled
offset. Consecutive event windows share 59~s for RMSSD and 89~s for SDNN. Pair counts reflect
ECG beat-quality checks.}
\label{fig:fallmeter-ecg-hrv}
\end{figure}

\paragraph{Descriptive ECG heart-rate variability}
RMSSD and SDNN means were lower in event windows than in matched controls at all endpoints
(Fig.~\ref{fig:fallmeter-ecg-hrv}). Mean RMSSD generally declined as the window endpoint
approached onset, from 75.0~ms at $-15$~s to 67.1~ms at the anchor. Control means stayed
near 102--103~ms. Mean SDNN varied less with the endpoint, staying between 60.2 and
65.5~ms versus 89.0~ms in controls. At the 5-s pre-event endpoint, the paired
differences were $-32.5$~ms for RMSSD and $-24.7$~ms for SDNN. Their pointwise 95\%
participant-block intervals spanned zero. At the event anchor, the corresponding
interval for the paired difference excluded zero for RMSSD ($[-89.8,-0.3]$~ms) and included
zero for SDNN ($[-67.6,5.7]$~ms).

\FloatBarrier

The prediction benchmarks below assess how well each sensor distinguished
event and control windows at specified warning leads in held-out participants.

\FloatBarrier

\subsection{Cross-participant timing heatmaps}
\begin{figure}[!htbp]
  \centering
  \includegraphics[width=\linewidth]{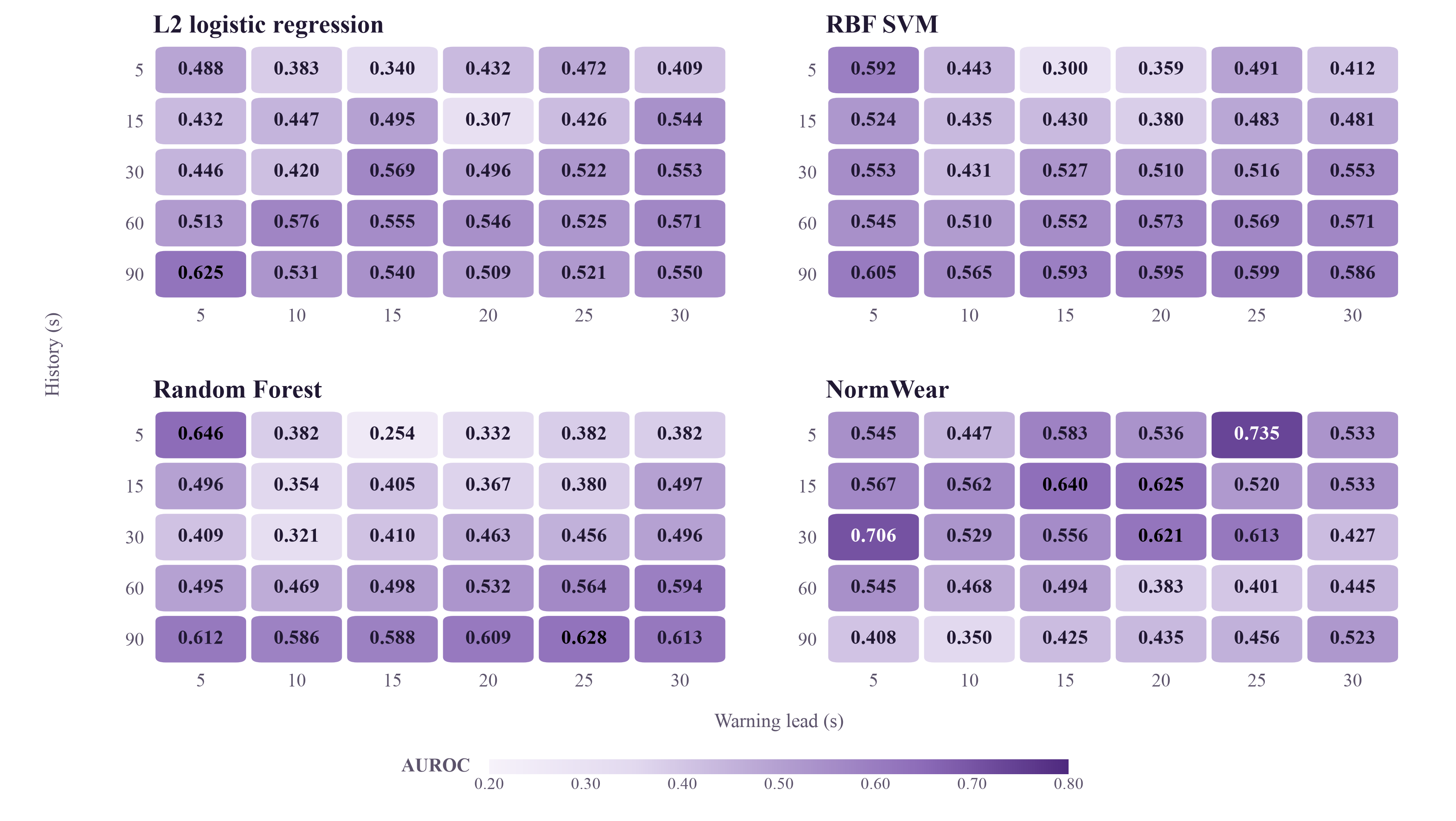}
  \caption{IMU prediction performance across history lengths and warning leads.
  Each cell shows the leave-one-participant-out AUROC on 42 matched event--control pairs
  from six participants. The three classical classifiers use Full-174 IMU features.
  NormWear uses frozen embeddings and an $L_2$ logistic regression head fitted within
  each training fold.}
  \label{fig:fallmeter-imu-timing-auroc}
\end{figure}

\paragraph{IMU prediction.}
The IMU sweep covered 30 combinations of history length and warning lead on 42 matched
event--control pairs from six participants. We held out one participant per fold
(Fig.~\ref{fig:fallmeter-imu-timing-auroc}). Among the four models shown, NormWear embeddings
with an $L_2$ logistic regression head gave the highest observed AUROC (0.735) at
5~s of history and a 25~s lead.

\begin{figure}[!htbp]
  \centering
  \includegraphics[width=\linewidth]{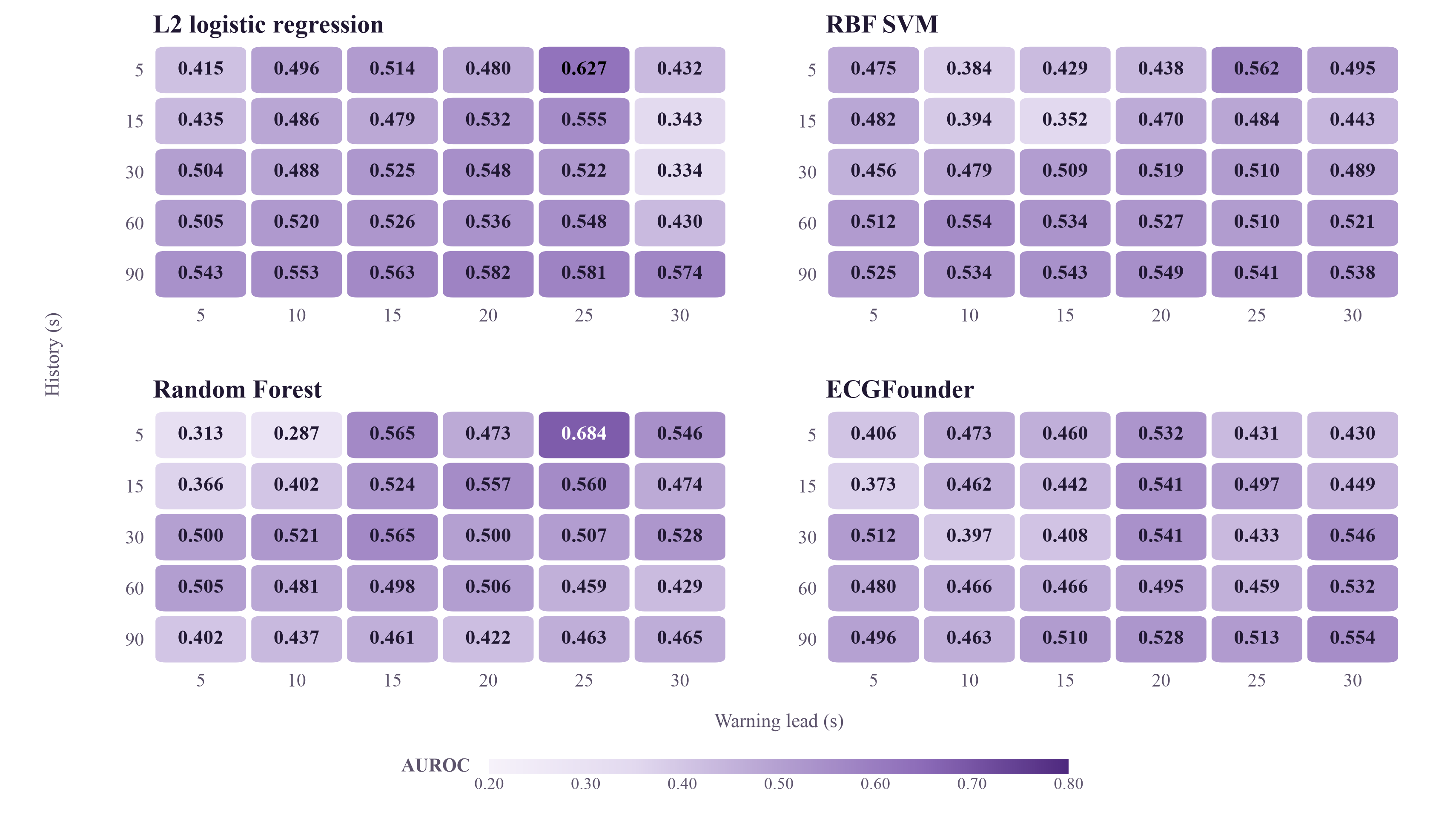}
  \caption{ECG prediction performance across history lengths and warning leads.
  Each cell shows the leave-one-participant-out AUROC on 58 matched event--control pairs
  from seven participants. The three classical classifiers use three cardiac features.
  ECGFounder uses frozen embeddings and an $L_2$ logistic regression head fitted within
  each training fold.}
  \label{fig:fallmeter-ecg-timing-auroc}
\end{figure}

\FloatBarrier
\Needspace{0.76\textheight}
\paragraph{ECG prediction.}
Figure~\ref{fig:fallmeter-ecg-timing-auroc} shows the same 30 timing settings on 58 matched
event--control pairs from seven participants with ECG coverage. Table~\ref{tab:fallmeter-ecg-only}
summarizes these four models and two additional ECG-only classifiers across the timing grid.
The IMU and ECG heatmaps use different coverage-eligible cohorts. Direct comparisons
use the shared pairs in Table~\ref{tab:fallmeter-adaptive-main}.

\FloatBarrier

\subsection{IMU and ECG fusion performance}
Table~\ref{tab:fallmeter-adaptive-main} compares ECG quality-adaptive fusion with
its two single-modality branches, equal-weight fusion (50/50), and five traditional
models at a 5-s history and a 25-s warning lead.
We selected this setting from the 30-setting sweep because ECG
quality-adaptive fusion had its highest AUROC on these held-out predictions.
NormWear alone had the highest AUROC (0.748) and AP (0.736), while ECG
quality-adaptive fusion reached 0.727 and 0.686. At the fixed score threshold of
0.5, equal-weight fusion (50/50) had the highest $F_1$ (0.709).

Equal-weight fusion reached its highest held-out AUROC with a 30-s history
and a 5-s lead. At that timing, combining the existing IMU and ECG
branch scores at equal weights gave AUROC 0.706, compared with 0.666 and 0.662 for
the individual branches. Adding handcrafted features to the IMU branch with the ECG
scores and weights held fixed gave the highest observed AUROC (0.725) and AP (0.735).
ECG quality-adaptive fusion reached 0.697 and 0.703.
Among the handcrafted-feature baselines evaluated under the current cutoff rule, the
RBF SVM had the highest AUROC at both timings (0.562 and 0.549).

Relative to fixed-weight fusion (80/20), the adaptive rule changed AUROC by $-0.007$
at the 25-s lead and $+0.007$ at the 5-s lead. The pointwise paired 95\%
participant-block intervals were $[-0.099,0.042]$ and $[-0.015,0.096]$. Both span
zero and are conditional on the selected settings and fitted models. The appendix
reports the full timing sweep for the original scoring rules and the threshold-based
metrics for ECG quality-adaptive fusion at the 5-s lead.

\begin{table}[!htbp]
\centering
\caption{Performance with a 5-s history and a 25-s warning lead. Inputs covered
$[-30,-25)$~s relative to the event or matched control anchor. Scores were pooled
across the five leave-one-participant-out folds (35 matched pairs, 70 windows).
Bold marks the highest value in each column.}
\label{tab:fallmeter-adaptive-main}
\small\sffamily
\setlength{\tabcolsep}{3pt}
\begin{tabularx}{\linewidth}{@{}>{\raggedright\arraybackslash}Xccccccc@{}}
\toprule
\textbf{Method} & \textbf{AUROC} & \textbf{AP} & \textbf{Precision} &
\textbf{Sensitivity} & \textbf{Specificity} & \textbf{F\textsubscript{1}} & \textbf{Accuracy} \\
\midrule
\multicolumn{8}{@{}l}{\textbf{Large model prediction}} \\
\quad IMU only (NormWear) & \textbf{0.748} & \textbf{0.736} & \textbf{0.727} & 0.686 & \textbf{0.743} & 0.706 & \textbf{0.714} \\
\quad ECG only (ECGFounder) & 0.443 & 0.460 & 0.478 & 0.629 & 0.314 & 0.543 & 0.471 \\
\quad Equal-weight fusion (50/50) & 0.674 & 0.647 & 0.636 & 0.800 & 0.543 & \textbf{0.709} & 0.671 \\
\quad ECG quality-adaptive fusion & 0.727 & 0.686 & 0.641 & 0.714 & 0.600 & 0.676 & 0.657 \\
\midrule
\multicolumn{8}{@{}l}{\textbf{Traditional machine learning models}} \\
\quad Logistic regression & 0.502 & 0.493 & 0.484 & 0.429 & 0.543 & 0.455 & 0.486 \\
\quad RBF SVM & 0.562 & 0.523 & 0.544 & \textbf{0.886} & 0.257 & 0.674 & 0.571 \\
\quad Decision tree & 0.532 & 0.579 & 0.500 & 0.629 & 0.371 & 0.557 & 0.500 \\
\quad Random forest & 0.517 & 0.496 & 0.533 & 0.686 & 0.400 & 0.600 & 0.543 \\
\quad XGBoost\textsuperscript{a} & 0.502 & 0.487 & 0.523 & 0.657 & 0.400 & 0.582 & 0.529 \\
\bottomrule
\end{tabularx}
\par\smallskip
\begin{minipage}{\linewidth}
\footnotesize
AP denotes average precision. For the classification metrics, a score~$\geq$~0.5
predicts a fall or near fall. Sensitivity equals recall. With 35 event and 35 control
windows, accuracy equals balanced accuracy. The traditional models averaged the scores
of IMU and ECG classifiers trained on handcrafted features.\par
\textsuperscript{a} Historical benchmark using the earlier IMU interpolation rule at
the prediction cutoff.
\end{minipage}
\end{table}

\FloatBarrier

\subsection{Input and modality ablations}
\paragraph{IMU input ablations.}
Table~\ref{tab:fallmeter-imu-means} reports mean scores and mean paired changes across
the 30 IMU timing settings. Full-174 with an RBF SVM gave the highest mean AUROC
(0.5094) and AP (0.5219).
In this four-input comparison, Compact-12 with an RBF SVM had the highest observed
AUROC (0.7166) and AP (0.6905), both at 5~s of history and a 5~s lead. Its participant-block
intervals were 0.5371--0.8209 for AUROC and 0.5677--0.7836 for AP. These intervals are
conditional on the setting selected from the grid.
Adding gait to the raw streams gave little mean change across the three classifiers.
The accompanying wearable supplement gives all 360 result rows, 180 paired contrasts and
gait coverage at every timing.

\begin{table}[!htbp]
\centering
\caption{IMU input ablations across 30 timing settings, each with 42 matched
event--control pairs (84 windows). Cells report AUROC / AP or their paired changes.
Paired changes were computed within each timing and then averaged.}
\label{tab:fallmeter-imu-means}
\small
\setlength{\tabcolsep}{5pt}
\begin{tabular*}{\linewidth}{@{\extracolsep{\fill}}lccc@{}}
\toprule
Input or paired contrast & Logistic regression & RBF SVM & Random forest \\
\midrule
\multicolumn{4}{@{}l}{\textit{Mean scores}} \\
Raw-26 & 0.4589 / 0.4913 & 0.4204 / 0.4635 & 0.3923 / 0.4455 \\
Raw-26 + gait & 0.4584 / 0.4912 & 0.4204 / 0.4636 & 0.3882 / 0.4471 \\
Compact-12 & 0.5017 / 0.5046 & 0.4717 / 0.4966 & 0.4862 / 0.5059 \\
Full-174 & 0.4914 / 0.5114 & 0.5094 / 0.5219 & 0.4739 / 0.4949 \\
\midrule
\multicolumn{4}{@{}l}{\textit{Mean paired changes}} \\
Raw-26 + gait minus Raw-26 & $-0.0005$ / $-0.0001$ & $+0.0000$ / $+0.0000$ & $-0.0041$ / $+0.0016$ \\
Compact-12 minus Full-174 & $+0.0102$ / $-0.0068$ & $-0.0377$ / $-0.0252$ & $+0.0123$ / $+0.0110$ \\
\bottomrule
\end{tabular*}
\end{table}

The appendix reports two reference timings (Tables~\ref{tab:fallmeter-imu-reference}
and~\ref{tab:fallmeter-raw-gait}). At the 5-s history and 5-s lead, the raw-input comparison
retained 84 windows, including 28 with all eight gait values missing. At that timing, adding gait changed
AUROC by $-0.0011$ (95\% interval $[-0.0100,0.0023]$) and AP by $-0.0004$
($[-0.0038,0.0010]$). Mean gait-cell missingness ranged from 82.1\% at 5~s to 17.7\% at 90~s.

\paragraph{Adding handcrafted features to the frozen IMU embedding}
At a 5-s history and 5-s lead, we trained four logistic heads on the same frozen
NormWear representation with 26 shoe channels. The embedding alone gave the highest
AUROC (0.611) and AP (0.615) among these four heads. For each feature addition, the
paired interval for the AUROC change included zero
(Table~\ref{tab:fallmeter-normwear26}).

\begin{table}[!htbp]
\centering
\caption{Frozen NormWear and logistic heads at a 5-s history and a 5-s lead (84 IMU windows).}
\label{tab:fallmeter-normwear26}
\small
\begin{tabular*}{\linewidth}{@{\extracolsep{\fill}}lrrrrr@{}}
\toprule
Logistic input & Width & AUROC & AP & bAcc & $F_1$ \\
\midrule
Embedding & 768 & 0.6105 & 0.6153 & 0.5714 & 0.5714 \\
Embedding + gait & 776 & 0.6060 & 0.6130 & 0.5476 & 0.5778 \\
Embedding + Compact-12 & 780 & 0.6100 & 0.5928 & 0.5714 & 0.5714 \\
Embedding + Full-174 & 942 & 0.5947 & 0.5933 & 0.5833 & 0.5882 \\
\bottomrule
\end{tabular*}
\end{table}

\paragraph{Modality contribution in the adaptive model.}
Removing ECG leaves the NormWear head score, and removing IMU leaves the ECGFounder
head score. At the 5-s history and 25-s lead, removing ECG increased AUROC by 0.020
and removing IMU reduced it by 0.284. At the 30-s history and 5-s lead, removing
ECG reduced AUROC by 0.031 and removing IMU reduced it by 0.035. These comparisons
use the same held-out windows as the adaptive model. The appendix reports the full
modality ablation across timings (Table~\ref{tab:fallmeter-adaptive-modalities}).

\FloatBarrier

\subsection{ECG-only benchmark summary}
Logistic regression on the three cardiac features had the highest mean AUROC (0.506)
and AP (0.520) across the 30 timing settings in Table~\ref{tab:fallmeter-ecg-only}.
With the same features, random forest reached the highest observed AUROC (0.684) with
a 5-s history and a 25-s lead. The logistic regression classifier on frozen
ECGFounder embeddings reached a peak AUROC of 0.554 with a 90-s history and a 30-s lead.

\begin{table}[!htbp]
\centering
\caption{ECG-only prediction on 58 matched event--control pairs from seven participants
with leave-one-participant-out validation. Mean scores summarize all 30 timing settings.
AP denotes average precision and is reported at the same timing as peak AUROC in the
rightmost block. A constant class-prior score yielded AUROC and AP of 0.500 at every
setting. Bold marks the highest value in each metric column.}
\label{tab:fallmeter-ecg-only}
\small
\setlength{\tabcolsep}{4pt}
\begin{tabularx}{\linewidth}{@{}>{\raggedright\arraybackslash}Xlccccc@{}}
\toprule
& & \multicolumn{2}{c}{Across 30 settings} & \multicolumn{3}{c}{At peak AUROC} \\
\cmidrule(lr){3-4}\cmidrule(l){5-7}
ECG input & Classifier & Mean AUROC & Mean AP & History / lead (s) & AUROC & AP \\
\midrule
Cardiac features & $L_2$ logistic regression & \textbf{0.506} & \textbf{0.520} & 5 / 25 & 0.627 & 0.622 \\
Cardiac features & RBF SVM & 0.492 & 0.513 & 5 / 25 & 0.562 & 0.536 \\
Cardiac features & Decision tree & 0.486 & 0.499 & 60 / 20 & 0.594 & 0.563 \\
Cardiac features & Random forest & 0.480 & 0.497 & 5 / 25 & \textbf{0.684} & \textbf{0.645} \\
Cardiac features & XGBoost & 0.486 & 0.502 & 5 / 25 & 0.651 & 0.644 \\
ECGFounder embeddings & $L_2$ logistic regression & 0.477 & 0.498 & 90 / 30 & 0.554 & 0.543 \\
\bottomrule
\end{tabularx}
\end{table}
\FloatBarrier

\subsection{Sensitivity analysis}
\label{sec:sensitivity}

\begin{figure}[!htbp]
\centering
\includegraphics[width=\linewidth]{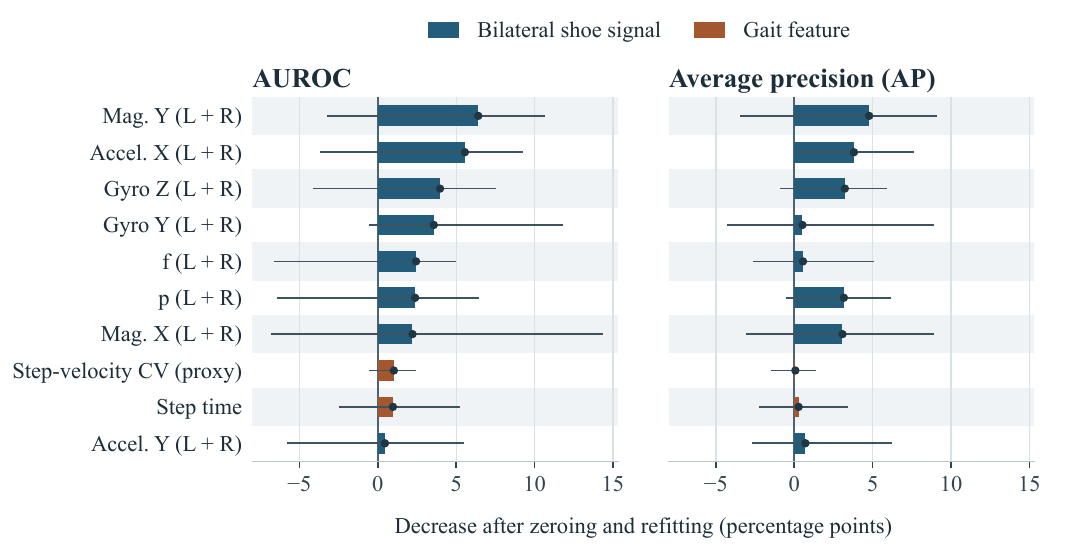}
\caption{Input-group ablation in the frozen NormWear-plus-gait model with a 30-s
history and a 10-s warning lead. Both panels use the same 84 held-out IMU windows
from six participants. The ten input groups are ordered by observed AUROC decrease.
Bars show the decrease in AUROC or average precision (AP) after zeroing the indicated
group and refitting the logistic regression head. Blue denotes bilateral shoe
signals and orange denotes gait features. Lines show pointwise 95\% confidence
intervals from paired participant-block bootstrap resampling.}
\label{fig:fallmeter-signal-contribution}
\end{figure}

\paragraph{Sensitivity to shoe signals and gait features}
The separate IMU-only NormWear-plus-gait experiment used 42 IMU pairs and a 30-s
history. At a 5-s lead, the complete-input AUROC was 0.689. The largest AUROC drop
followed zeroing of the stride-based step-velocity variability proxy ($0.026$,
pointwise 95\% interval $[0.007,0.057]$), and the largest AP drop followed zeroing of
the vertical accelerometer axes ($0.051$). At a 10-s lead, the complete-input AUROC
was 0.528 and all ten pointwise AUROC intervals in the ranked ablation
(Fig.~\ref{fig:fallmeter-signal-contribution}) spanned zero. The largest observed
drops followed zeroing of the bilateral $y$-axis magnetometer ($0.064$) and
$x$-axis accelerometer ($0.056$).

\FloatBarrier

\paragraph{Performance by recording day}
We grouped the held-out participant scores from the 30-s history and 5-s lead
comparison by the seven recording days. Each day contributed one to eight matched
pairs. On the single-pair day, all three fusion rules ranked the event above
the control, giving AUROC 1.000 from that single comparison. Across the six days
with at least two pairs, AUROC ranged from 0.531 to 0.833 for equal-weight fusion,
0.500 to 0.833 for fixed-weight fusion (80/20), and 0.516 to 0.806 for ECG
quality-adaptive fusion. Relative to equal weighting, the adaptive rule had higher
AUROC on three of those six days, lower AUROC on two, and the same AUROC on one.
Figure~\ref{fig:fallmeter-normwear-fusion-days} in the appendix shows the
equal-weight results for all seven days. The day-level estimates describe
variation in the existing held-out scores.

\FloatBarrier
\section{Conclusion}
This study addressed two gaps in wearable fall prediction for people with
parkinson. First, five seconds of shoe motion recorded 30 to 25~s before the
annotated onset of a fall or near fall distinguished pre-event windows from
matched control windows in held-out participants (AUROC 0.748). Second, direct
comparisons showed how the contribution of chest ECG varied with timing. At the
25-s lead, ECG quality-adaptive fusion achieved an AUROC of 0.727, higher than
ECG alone (0.443) and lower than shoe IMU alone (0.748). With a 30-s history
ending 5~s before onset, the same fusion rule reached 0.697, compared with 0.666
for IMU alone and 0.662 for ECG alone. At a score threshold of 0.5, fusion
correctly classified 48 of the 70 windows at this shorter lead, compared with 44
for IMU and 41 for ECG. Both timings were selected from the exploratory sweep.

If a warning can be delivered 25~s before loss of balance, a person with
Parkinson's disease may have time to respond to an audiovisual cue by pausing,
adjusting posture, or reaching for support. The shoe sensors and lightweight
chest patch leave the wearer's hands free. A future
walking aid could use the warning to engage a stabilizing support, such as a
retractable support leg. Whether such cues or devices prevent falls requires
prospective testing.

This exploratory study recorded events during supervised laboratory tasks with
an overhead safety harness. Of the 35 matched events, 32 were near falls and
three were falls. The shared cohort included four participants with Parkinson's
disease and one with progressive supranuclear palsy, too few to compare
performance by diagnosis or disease stage. A larger study spanning a wider range
of Parkinson's disease severity should test the system during daily activities.
Continuous recordings would allow us to measure the proportion of wear time
with usable, synchronized shoe and ECG signals, the fraction of falls detected,
false alerts per hour, and the time from each alert to event onset. Wearer
feedback would establish whether the shoes and patch are comfortable over
prolonged use.

\bibliographystyle{abbrvnat}
\bibliography{references}

\clearpage
\useRomanappendicesfalse
\appendices
\section{Additional Details}

\subsection{NUSHU input channels and derived features}
\label{sec:nushu-inputs}
Table~\ref{tab:nushu-inputs} lists the NUSHU streams in their input order for one shoe.
The main NormWear branch and Full-174 use 28 channels, with the left shoe followed
by the right shoe. Raw-26 omits \texttt{activity} from each shoe. We use the \texttt{t} field
for time alignment.

\begin{table}[!htbp]
  \caption{Recorded NUSHU channels per shoe and the Full-174 features per window.}
  \label{tab:nushu-inputs}
  \centering
  \small
  \renewcommand{\arraystretch}{1.14}
  \begin{tabularx}{\linewidth}{@{}>{\raggedright\arraybackslash}p{0.25\linewidth}r>{\raggedright\arraybackslash}X@{}}
    \toprule
    \textbf{Export key or feature group} & \textbf{Count} & \textbf{Description} \\
    \midrule
    \multicolumn{3}{@{}l}{\textit{Recorded channels per shoe}} \\
    \texttt{xl.x}, \texttt{xl.y}, \texttt{xl.z} & 3 & Linear acceleration along the three shoe sensor axes. \\
    \texttt{omega.x}, \texttt{omega.y}, \texttt{omega.z} & 3 & Angular velocity about the three shoe sensor axes. \\
    \texttt{mag.x}, \texttt{mag.y}, \texttt{mag.z} & 3 & Magnetic field along the three shoe sensor axes. \\
    \texttt{p} & 1 & Auxiliary stream with values consistent with pressure. Units were unavailable. \\
    \texttt{T} & 1 & Auxiliary stream with values consistent with temperature. Units were unavailable. \\
    \texttt{f} & 1 & Auxiliary stream with unverified physical meaning and units. \\
    \texttt{vibration} & 1 & Device export field. \\
    \texttt{activity} & 1 & Device export field. \\
    \textbf{Total per shoe} & \textbf{14} & \textbf{28 channels across both shoes.} \\
    \midrule
    \multicolumn{3}{@{}l}{\textit{Full-174 features per window}} \\
    Time-domain summaries & 112 & Mean, standard deviation, root mean square (RMS), interquartile
      range, 95th percentile, maximum, and RMS of successive differences for each of the six
      triaxial magnitudes and ten scalar streams. \\
    Spectral summaries & 32 & Peak frequency within 0.3--10~Hz and the fraction of power in that
      band that falls in 0.5--3~Hz, estimated by Welch's method for the same 16 signals. \\
    Axis-wise variability & 18 & Standard deviation of each $x$, $y$, and $z$ axis for acceleration,
      angular velocity, and magnetic field on each shoe. \\
    Between-shoe correlation & 3 & Pearson correlation of the left and right magnitude time series
      for each of the three triaxial sensor types. \\
    Between-shoe asymmetry & 9 & Asymmetry in magnitude standard deviation, RMS, and 95th percentile
      between the two shoes for each of the three triaxial sensor types. \\
    \textbf{Total per window} & \textbf{174} & Count before removal of all-missing features within a training fold. \\
    \bottomrule
  \end{tabularx}

  \vspace{4pt}
  \begin{minipage}{\linewidth}
  \footnotesize
  For a statistic $S$, between-shoe asymmetry is $2|S_L-S_R|/(|S_L|+|S_R|+10^{-12})$.
  \end{minipage}
\end{table}

\subsection{Supporting wearable analyses}
\paragraph{Feature-level observations at 5, 10, and 30 seconds.}
We compared 5-, 10-, and 30-s histories at a fixed 5-s warning lead after inspecting the
timing heatmaps. The original grid included 5- and 30-s histories. We extracted a 10-s history
from the same aligned recordings and retained the same matched anchors and participant
folds. Gait speed was lower in the pre-event windows at all three durations, with mean
paired differences of $-0.077$, $-0.085$, and $-0.068$~m/s. Its pointwise intervals for
$d_z$ included zero at each duration. The shortest windows also limited the number of
complete gait cycles. Only four pairs contributed step time and one contributed double
support at 5~s, rising to 22 and 18 pairs at 30~s (Table~\ref{tab:fallmeter-window-effects}).
At 30~s, the stride speed CV proxy had a positive effect estimate
($d_z=0.49$, pointwise 95\% interval $[0.08,0.74]$ on 27 pairs from six participants).
The number of complete pairs varied across metrics and durations.

\begin{table}[!htbp]
\centering
\caption{Paired feature effects at a fixed 5-s lead. Each cell gives the number of complete
pairs and Cohen's $d_z$ for the event minus control difference. A dash indicates an
undefined effect.}
\label{tab:fallmeter-window-effects}
\small
\begin{tabular*}{\linewidth}{@{\extracolsep{\fill}}lrrr@{}}
\toprule
Feature & 5 s & 10 s & 30 s \\
\midrule
Gait speed & 20 / -0.22 & 25 / -0.26 & 33 / -0.21 \\
Step time & 4 / 0.01 & 18 / 0.17 & 22 / -0.11 \\
Double support time & 1 / -- & 11 / -0.34 & 18 / -0.11 \\
Stride speed CV proxy & 6 / -0.00 & 19 / 0.41 & 27 / 0.49 \\
Step time asymmetry & 3 / 0.53 & 15 / 0.40 & 21 / 0.35 \\
Swing time asymmetry & 4 / 0.09 & 18 / -0.05 & 23 / 0.28 \\
Median-derived heart rate & 53 / -0.04 & 54 / -0.12 & 57 / 0.16 \\
\bottomrule
\end{tabular*}
\end{table}

\FloatBarrier

\begin{figure}[!htbp]
  \centering
  \includegraphics[width=\linewidth]{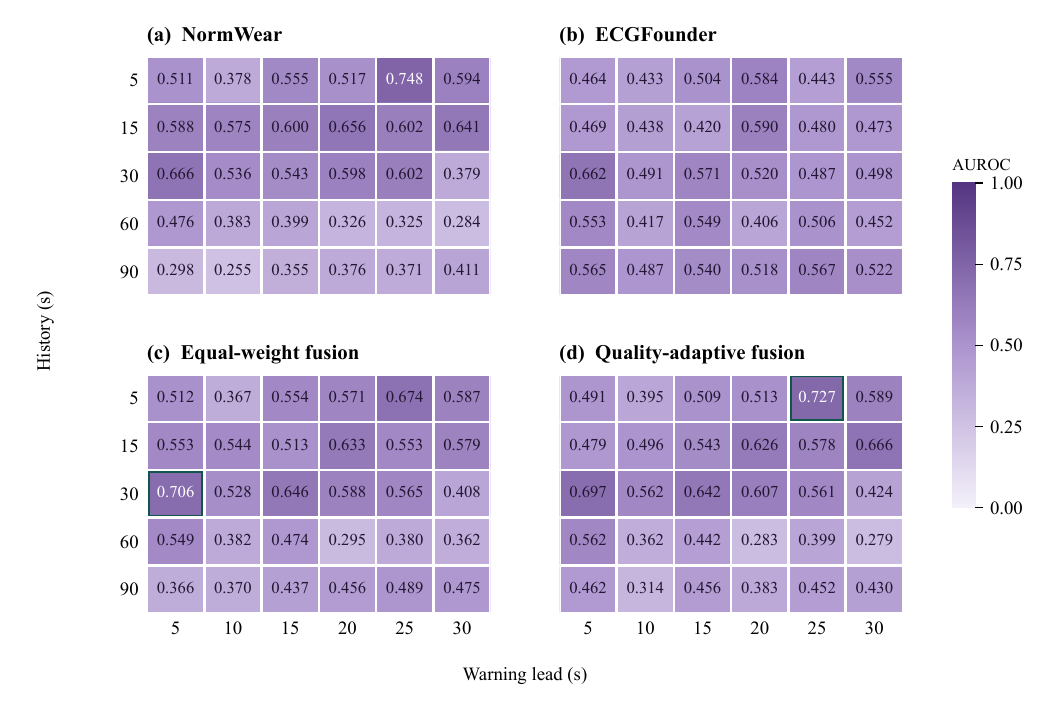}
  \caption{Leave-one-participant-out AUROC across 30 matched timings. Panels show (a) NormWear
  alone, (b) ECGFounder alone, (c) equal-weight fusion, and (d) quality-adaptive fusion. Each cell evaluates
  the same 35 event--control pairs from five participants. Outlined cells mark the two
  timing settings where the adaptive and equal-weight methods reached their respective
  highest observed AUROC.}
  \label{fig:fallmeter-adaptive-timing}
\end{figure}

\paragraph{Full frozen-encoder timing sweep.}
Figure~\ref{fig:fallmeter-adaptive-timing} shows the held-out AUROC for each branch,
equal-weight fusion (50/50), and ECG quality-adaptive fusion on 35 pairs from five
participants. Table~\ref{tab:fallmeter-adaptive-modalities} reports AUROC and AP across
all timings for those four scoring rules and training-fitted fixed-weight fusion.
The strongest adaptive setting used 5~s of history and a 25-s warning lead. Its AUROC
was 0.727 and its average precision was 0.686. At the same timing, AUROC was 0.748 for
NormWear, 0.443 for ECGFounder, 0.674 for equal weighting, and 0.684 for a fitted
constant weight. The adaptive gain over equal weighting was 0.053 (paired pointwise
95\% interval $[-0.004,0.190]$).

The best equal-weight setting used 30~s of history and a 5-s lead. At that timing,
equal weighting reached 0.706, above both individual branches (0.666 and 0.662) and
slightly above quality-adaptive fusion (0.697). At a 30-s history and 10-s lead,
quality weighting increased AUROC from 0.528 to 0.562 (paired pointwise 95\% interval
for the change $[-0.017,0.111]$). Across the 30 settings, quality weighting improved
AUROC over equal weighting in 13 and lowered it in 17. Mean AUROC was 0.498 for
quality weighting and 0.504 for equal weighting, while mean average precision was
0.531 and 0.516, respectively. Gains depended on timing.

For ECG quality-adaptive fusion, the 95\% participant-block AUROC interval was
$[0.641,0.990]$ at the 5-s history and 25-s lead and $[0.621,0.826]$ at the 30-s
history and 5-s lead. Table~\ref{tab:fallmeter-adaptive-main} gives the classification
metrics at the 25-s lead. At the 5-s lead, balanced accuracy, $F_1$, precision,
sensitivity, and specificity were all 0.686 at the same score threshold of 0.5.

\FloatBarrier

\begingroup
\small
\setlength{\tabcolsep}{4pt}
\begin{longtable}{@{\extracolsep{\fill}}rrccccc@{}}
\caption{Single-modality scores and three fusion rules across all 30 timing settings.
Each cell gives AUROC / AP on the same 35 matched pairs from five participants.}
\label{tab:fallmeter-adaptive-modalities}\\
\toprule
\shortstack{History\\(s)} & \shortstack{Lead\\(s)} &
\shortstack{IMU only\\(NormWear)} & \shortstack{ECG only\\(ECGFounder)} &
\shortstack{Equal-weight\\(50/50)} & \shortstack{Training-fitted\\fixed weight} &
\shortstack{ECG quality-\\adaptive fusion} \\
\midrule
\endfirsthead
\multicolumn{7}{@{}l}{\tablename~\thetable\ (continued)}\\
\toprule
\shortstack{History\\(s)} & \shortstack{Lead\\(s)} &
\shortstack{IMU only\\(NormWear)} & \shortstack{ECG only\\(ECGFounder)} &
\shortstack{Equal-weight\\(50/50)} & \shortstack{Training-fitted\\fixed weight} &
\shortstack{ECG quality-\\adaptive fusion} \\
\midrule
\endhead
\midrule
\multicolumn{7}{r@{}}{\footnotesize Continued on the next page}\\
\endfoot
\bottomrule
\endlastfoot
5 & 5 & 0.511 / 0.498 & 0.464 / 0.518 & 0.512 / 0.493 & 0.506 / 0.486 & 0.491 / 0.495 \\
5 & 10 & 0.378 / 0.446 & 0.433 / 0.479 & 0.367 / 0.416 & 0.386 / 0.425 & 0.395 / 0.475 \\
5 & 15 & 0.555 / 0.581 & 0.504 / 0.497 & 0.554 / 0.547 & 0.482 / 0.503 & 0.509 / 0.533 \\
5 & 20 & 0.517 / 0.550 & 0.584 / 0.613 & 0.571 / 0.542 & 0.530 / 0.517 & 0.513 / 0.539 \\
5 & 25 & 0.748 / 0.736 & 0.443 / 0.460 & 0.674 / 0.647 & 0.684 / 0.644 & 0.727 / 0.686 \\
5 & 30 & 0.594 / 0.642 & 0.555 / 0.613 & 0.587 / 0.626 & 0.562 / 0.611 & 0.589 / 0.626 \\
\addlinespace[2pt]
15 & 5 & 0.588 / 0.585 & 0.469 / 0.507 & 0.553 / 0.550 & 0.522 / 0.526 & 0.479 / 0.495 \\
15 & 10 & 0.575 / 0.560 & 0.438 / 0.507 & 0.544 / 0.537 & 0.502 / 0.513 & 0.496 / 0.563 \\
15 & 15 & 0.600 / 0.564 & 0.420 / 0.472 & 0.513 / 0.482 & 0.511 / 0.486 & 0.543 / 0.521 \\
15 & 20 & 0.656 / 0.679 & 0.590 / 0.655 & 0.633 / 0.575 & 0.638 / 0.577 & 0.626 / 0.618 \\
15 & 25 & 0.602 / 0.658 & 0.480 / 0.489 & 0.553 / 0.558 & 0.553 / 0.560 & 0.578 / 0.603 \\
15 & 30 & 0.641 / 0.671 & 0.473 / 0.539 & 0.579 / 0.636 & 0.601 / 0.646 & 0.666 / 0.731 \\
\addlinespace[2pt]
30 & 5 & 0.666 / 0.686 & 0.662 / 0.673 & 0.706 / 0.701 & 0.707 / 0.706 & 0.697 / 0.703 \\
30 & 10 & 0.536 / 0.602 & 0.491 / 0.532 & 0.528 / 0.536 & 0.525 / 0.552 & 0.562 / 0.588 \\
30 & 15 & 0.543 / 0.614 & 0.571 / 0.534 & 0.646 / 0.612 & 0.642 / 0.623 & 0.642 / 0.638 \\
30 & 20 & 0.598 / 0.619 & 0.520 / 0.524 & 0.588 / 0.636 & 0.591 / 0.634 & 0.607 / 0.645 \\
30 & 25 & 0.602 / 0.597 & 0.487 / 0.494 & 0.565 / 0.576 & 0.562 / 0.583 & 0.561 / 0.584 \\
30 & 30 & 0.379 / 0.453 & 0.498 / 0.504 & 0.408 / 0.444 & 0.420 / 0.446 & 0.424 / 0.464 \\
\addlinespace[2pt]
60 & 5 & 0.476 / 0.511 & 0.553 / 0.558 & 0.549 / 0.508 & 0.525 / 0.498 & 0.562 / 0.520 \\
60 & 10 & 0.383 / 0.464 & 0.417 / 0.514 & 0.382 / 0.448 & 0.381 / 0.444 & 0.362 / 0.450 \\
60 & 15 & 0.399 / 0.467 & 0.549 / 0.528 & 0.474 / 0.482 & 0.435 / 0.476 & 0.442 / 0.484 \\
60 & 20 & 0.326 / 0.424 & 0.406 / 0.474 & 0.295 / 0.388 & 0.247 / 0.370 & 0.283 / 0.402 \\
60 & 25 & 0.325 / 0.423 & 0.506 / 0.501 & 0.380 / 0.421 & 0.358 / 0.413 & 0.399 / 0.455 \\
60 & 30 & 0.284 / 0.406 & 0.452 / 0.480 & 0.362 / 0.412 & 0.298 / 0.385 & 0.279 / 0.406 \\
\addlinespace[2pt]
90 & 5 & 0.298 / 0.384 & 0.565 / 0.581 & 0.366 / 0.408 & 0.373 / 0.411 & 0.462 / 0.459 \\
90 & 10 & 0.255 / 0.369 & 0.487 / 0.483 & 0.370 / 0.420 & 0.350 / 0.414 & 0.314 / 0.390 \\
90 & 15 & 0.355 / 0.431 & 0.540 / 0.524 & 0.437 / 0.444 & 0.374 / 0.414 & 0.456 / 0.482 \\
90 & 20 & 0.376 / 0.435 & 0.518 / 0.508 & 0.456 / 0.489 & 0.410 / 0.447 & 0.383 / 0.453 \\
90 & 25 & 0.371 / 0.425 & 0.567 / 0.559 & 0.489 / 0.483 & 0.475 / 0.468 & 0.452 / 0.465 \\
90 & 30 & 0.411 / 0.441 & 0.522 / 0.521 & 0.475 / 0.478 & 0.471 / 0.476 & 0.430 / 0.450 \\
\end{longtable}
\endgroup

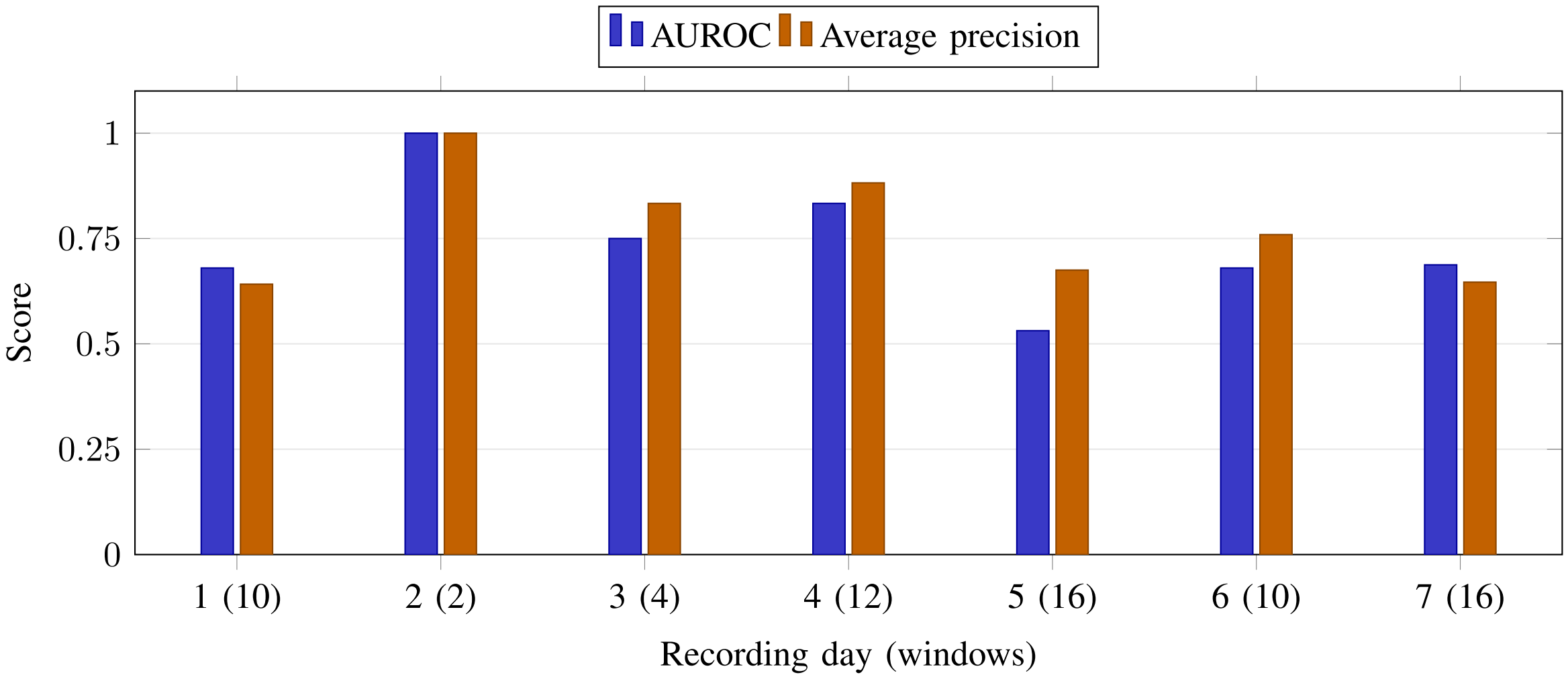
\begin{figure}[!htbp]
\centering
\begin{tikzpicture}
\begin{axis}[ybar,bar width=9pt,width=0.88\linewidth,height=0.26\textheight,
  ymin=0,ymax=1.1,xmin=0.5,xmax=7.5,xtick={1,2,3,4,5,6,7},
  xticklabels={1 (10),2 (2),3 (4),4 (12),5 (16),6 (10),7 (16)},
  xlabel={Recording day (windows)}, ylabel={Score}, ytick={0,.25,.5,.75,1},
  ymajorgrids,grid style={gray!18},
  legend style={at={(0.5,1.05)},anchor=south,legend columns=2,font={\normalfont\rmfamily\small}},
  tick label style={font={\normalfont\rmfamily\small}},
  label style={font={\normalfont\rmfamily\small}}]
\addplot[fill=blue!55!gray,draw=blue!60!black] coordinates {(1,0.68)(2,1)(3,0.75)(4,0.83333333)(5,0.53125)(6,0.68)(7,0.6875)};
\addplot[fill=orange!76!black,draw=orange!55!black] coordinates {(1,0.64166667)(2,1)(3,0.83333333)(4,0.88194444)(5,0.67505342)(6,0.75928571)(7,0.64650974)};
\legend{AUROC,Average precision}
\end{axis}
\end{tikzpicture}
\caption{AUROC and average precision for equal-weight NormWear--ECGFounder fusion on
seven recording days at a 30-s history and 5-s lead. The five leave-one-participant-out
folds produced the scores, which were grouped by day. Parentheses give window counts.}
\label{fig:fallmeter-normwear-fusion-days}
\end{figure}

\paragraph{NormWear--ECGFounder fusion by recording day.}
We grouped the participant-held-out scores from the equal-weight NormWear--ECGFounder
fusion by recording day (Fig.~\ref{fig:fallmeter-normwear-fusion-days}). Among the 30
timing settings for this model, a 30-s history and a 5-s lead gave the highest pooled
AUROC (0.706) and an average precision (AP) of 0.701 across 35 matched pairs from
five participants. Both metrics were computed from the individual scores on each of
the seven recording days. Day~2 contained one pair.

\FloatBarrier

\paragraph{IMU input comparisons at reference timings}
The first table shows the four IMU representations at a 30-s history and a 10-s lead.
The second isolates the effect of adding gait summaries to Raw-26 at a 5-s history
and a 5-s lead. Both use the 42-pair IMU-only cohort.

\begin{table}[!htbp]
\centering
\caption{Matched IMU comparison at a 30-s history and 10-s lead. Cells give AUROC / AP.}
\label{tab:fallmeter-imu-reference}
\small
\setlength{\tabcolsep}{5pt}
\begin{tabular*}{\linewidth}{@{\extracolsep{\fill}}lccc@{}}
\toprule
Input & Logistic & RBF SVM & Random forest \\
\midrule
Raw-26 & 0.4002 / 0.4727 & 0.3656 / 0.4425 & 0.2800 / 0.3947 \\
Raw-26 + gait & 0.4025 / 0.4754 & 0.3656 / 0.4425 & 0.2920 / 0.4110 \\
Compact-12 & 0.3316 / 0.3989 & 0.2449 / 0.3676 & 0.3577 / 0.4122 \\
Full-174 & 0.4195 / 0.4518 & 0.4314 / 0.4574 & 0.3209 / 0.3912 \\
\bottomrule
\end{tabular*}
\end{table}

\begin{table}[!htbp]
\centering
\caption{Raw shoe inputs with and without gait, using logistic regression at 5~s of history and a 5~s lead.}
\label{tab:fallmeter-raw-gait}
\small
\setlength{\tabcolsep}{5pt}
\begin{tabular*}{\linewidth}{@{\extracolsep{\fill}}lrrrr@{}}
\toprule
Input & AUROC & AP & bAcc & $F_1$ \\
\midrule
Raw-26 & 0.4246 & 0.4517 & 0.3929 & 0.4632 \\
Raw-26 + gait & 0.4235 & 0.4513 & 0.4048 & 0.4681 \\
\bottomrule
\end{tabular*}
\end{table}

\paragraph{Group-wise contribution in the raw and gait model.}
At the 30-s history and 10-s lead, we refitted the Raw-26 + gait logistic model in its original
participant folds and reproduced the benchmark scores. We treated the 26 waveforms and
eight gait values as 34 input groups. For each group we shuffled complete group inputs
within each held-out participant 100 times, with the fold model fixed. The difference
between the original and shuffled scores measures how the model used that group in this
comparison. The right shoe's vertical magnetometer gave the largest mean AP decrease
(0.0273). The eight gait-group AP changes ranged from $-0.0014$ to 0.0000. The model's
unpermuted AUROC was 0.4025 and AP was 0.4754. These contributions describe a weak
baseline and can depend on correlated input groups. The supplement reports all 34 changes.

\paragraph{Feature-based adaptive fusion pilot.}
This separate experiment used the same 35 paired test anchors at a 5-s history and
5-s lead. The two logistic heads were trained on their modality-specific pools
(92 eligible IMU windows and 122 eligible ECG windows before participant exclusion).
The IMU head used Compact-12 or Full-174 and the ECG head used the three cardiac
features. We fitted each fusion coefficient using shared windows from the inner
participant holdouts, with the same quality-weighting rule as the encoder-based model.

Table~\ref{tab:fallmeter-adaptive} compares the fusion rules on the same 70 held-out paired
windows. Removing ECG ($-\mathrm{ECG}$) from Compact-12 gave the highest observed
AUROC (0.653) and AP (0.603). The ECG branch alone ($-\mathrm{IMU}$) reached AUROC 0.427
and AP 0.455.
Among the tested compact fusions, equal weights achieved the highest AP (0.594), with an
AUROC of 0.626 shared by quality weighting. Quality weighting gave a higher $F_1$ (0.629
versus 0.620). With the full shoe branch, quality weighting raised AUROC by 0.089 relative to
equal weighting, with a paired 95\% interval of $[-0.041,0.232]$ and a change in AP of
$-0.001$. These are paired pilot estimates from five participants. The fallback was checked
by masking ECG scores. Performance during natural ECG dropout requires a separate evaluation.

\begin{table}[!htbp]
\centering
\caption{Matched IMU--ECG fusion pilot at 5~s of history and a 5~s lead (35 pairs, five participants).}
\label{tab:fallmeter-adaptive}
\small
\setlength{\tabcolsep}{5pt}
\begin{tabular*}{\linewidth}{@{\extracolsep{\fill}}llrrrr@{}}
\toprule
Shoe input & Scoring rule & AUROC & AP & bAcc & $F_1$ \\
\midrule
Full-174 & IMU only ($-\mathrm{ECG}$) & 0.522 & 0.563 & 0.486 & 0.471 \\
Full-174 & Equal weights & 0.493 & 0.541 & 0.471 & 0.448 \\
Full-174 & Fitted constant weight & 0.396 & 0.445 & 0.386 & 0.271 \\
Full-174 & Quality-weighted ECG & 0.582 & 0.540 & 0.586 & 0.613 \\
Compact-12 & IMU only ($-\mathrm{ECG}$) & 0.653 & 0.603 & 0.657 & 0.647 \\
Compact-12 & Equal weights & 0.626 & 0.594 & 0.614 & 0.620 \\
Compact-12 & Fitted constant weight & 0.571 & 0.540 & 0.543 & 0.529 \\
Compact-12 & Quality-weighted ECG & 0.626 & 0.583 & 0.629 & 0.629 \\
 & ECG only ($-\mathrm{IMU}$) & 0.427 & 0.455 & 0.457 & 0.525 \\
\bottomrule
\end{tabular*}
\end{table}

\FloatBarrier

\clearpage
\section{Wearable supplementary tables}
\label{sec:fallmeter-supplement}
\begingroup
\setlength{\tabcolsep}{4pt}
The IMU timing comparison used 42 event--control pairs from six participants at every
setting. Lead is the time from the end of the input window to its event or control anchor,
in seconds. All scores pool leave-one-participant-out predictions. AP is average precision.
bAcc is balanced accuracy. Raw-26 excludes the two \texttt{activity} channels. Full-174
summarizes all 28 export streams. Raw-26 + gait appends eight window-level values to the
same flattened sample vector. Width gives the nominal estimator input count.

\subsection{Complete IMU timing results}
\small
\subsubsection{5-second history}
\begin{longtable}{@{\extracolsep{\fill}}rllrrrrrrrr@{}}
\caption{All held-out results for a 5-s history, ordered by lead.} \\
\toprule
Lead & Classifier & Input & Width & AUROC & AP & bAcc & $F_1$ & Prec. & Sens. & Spec. \\
\midrule
\endfirsthead
\toprule
Lead & Classifier & Input & Width & AUROC & AP & bAcc & $F_1$ & Prec. & Sens. & Spec. \\
\midrule
\endhead
\bottomrule
\endfoot
5 & Logistic & Raw-26 & 13000 & 0.425 & 0.452 & 0.393 & 0.463 & 0.415 & 0.524 & 0.262 \\
5 & Logistic & Raw-26 + gait & 13008 & 0.423 & 0.451 & 0.405 & 0.468 & 0.423 & 0.524 & 0.286 \\
5 & Logistic & Compact-12 & 12 & 0.670 & 0.617 & 0.667 & 0.674 & 0.659 & 0.690 & 0.643 \\
5 & Logistic & Full-174 & 174 & 0.486 & 0.524 & 0.464 & 0.444 & 0.462 & 0.429 & 0.500 \\
5 & RBF SVM & Raw-26 & 13000 & 0.547 & 0.538 & 0.595 & 0.553 & 0.618 & 0.500 & 0.690 \\
5 & RBF SVM & Raw-26 + gait & 13008 & 0.546 & 0.538 & 0.595 & 0.553 & 0.618 & 0.500 & 0.690 \\
5 & RBF SVM & Compact-12 & 12 & 0.717 & 0.691 & 0.679 & 0.716 & 0.642 & 0.810 & 0.548 \\
5 & RBF SVM & Full-174 & 174 & 0.592 & 0.594 & 0.571 & 0.640 & 0.552 & 0.762 & 0.381 \\
\end{longtable}

\subsubsection{15-second history}
\begin{longtable}{@{\extracolsep{\fill}}rllrrrrrrrr@{}}
\caption{All held-out results for a 15-s history, ordered by lead.} \\
\toprule
Lead & Classifier & Input & Width & AUROC & AP & bAcc & $F_1$ & Prec. & Sens. & Spec. \\
\midrule
\endfirsthead
\toprule
Lead & Classifier & Input & Width & AUROC & AP & bAcc & $F_1$ & Prec. & Sens. & Spec. \\
\midrule
\endhead
\bottomrule
\endfoot
5 & Logistic & Raw-26 & 39000 & 0.473 & 0.500 & 0.464 & 0.444 & 0.462 & 0.429 & 0.500 \\
5 & Logistic & Raw-26 + gait & 39008 & 0.476 & 0.502 & 0.476 & 0.450 & 0.474 & 0.429 & 0.524 \\
5 & Logistic & Compact-12 & 12 & 0.552 & 0.536 & 0.548 & 0.537 & 0.550 & 0.524 & 0.571 \\
5 & Logistic & Full-174 & 174 & 0.432 & 0.466 & 0.429 & 0.400 & 0.421 & 0.381 & 0.476 \\
5 & RBF SVM & Raw-26 & 39000 & 0.415 & 0.458 & 0.452 & 0.378 & 0.438 & 0.333 & 0.571 \\
5 & RBF SVM & Raw-26 + gait & 39008 & 0.415 & 0.458 & 0.452 & 0.378 & 0.438 & 0.333 & 0.571 \\
5 & RBF SVM & Compact-12 & 12 & 0.622 & 0.565 & 0.619 & 0.660 & 0.596 & 0.738 & 0.500 \\
5 & RBF SVM & Full-174 & 174 & 0.524 & 0.551 & 0.500 & 0.462 & 0.500 & 0.429 & 0.571 \\
\end{longtable}

\subsubsection{30-second history}
\begin{longtable}{@{\extracolsep{\fill}}rllrrrrrrrr@{}}
\caption{All held-out results for a 30-s history, ordered by lead.} \\
\toprule
Lead & Classifier & Input & Width & AUROC & AP & bAcc & $F_1$ & Prec. & Sens. & Spec. \\
\midrule
\endfirsthead
\toprule
Lead & Classifier & Input & Width & AUROC & AP & bAcc & $F_1$ & Prec. & Sens. & Spec. \\
\midrule
\endhead
\bottomrule
\endfoot
5 & Logistic & Raw-26 & 78000 & 0.476 & 0.531 & 0.476 & 0.389 & 0.467 & 0.333 & 0.619 \\
5 & Logistic & Raw-26 + gait & 78008 & 0.476 & 0.531 & 0.476 & 0.389 & 0.467 & 0.333 & 0.619 \\
5 & Logistic & Compact-12 & 12 & 0.415 & 0.435 & 0.417 & 0.310 & 0.379 & 0.262 & 0.571 \\
5 & Logistic & Full-174 & 174 & 0.446 & 0.448 & 0.440 & 0.390 & 0.429 & 0.357 & 0.524 \\
5 & RBF SVM & Raw-26 & 78000 & 0.368 & 0.436 & 0.381 & 0.297 & 0.344 & 0.262 & 0.500 \\
5 & RBF SVM & Raw-26 + gait & 78008 & 0.368 & 0.436 & 0.381 & 0.297 & 0.344 & 0.262 & 0.500 \\
5 & RBF SVM & Compact-12 & 12 & 0.434 & 0.448 & 0.464 & 0.471 & 0.465 & 0.476 & 0.452 \\
5 & RBF SVM & Full-174 & 174 & 0.553 & 0.557 & 0.571 & 0.526 & 0.588 & 0.476 & 0.667 \\
\end{longtable}

\subsubsection{60-second history}
\begin{longtable}{@{\extracolsep{\fill}}rllrrrrrrrr@{}}
\caption{All held-out results for a 60-s history, ordered by lead.} \\
\toprule
Lead & Classifier & Input & Width & AUROC & AP & bAcc & $F_1$ & Prec. & Sens. & Spec. \\
\midrule
\endfirsthead
\toprule
Lead & Classifier & Input & Width & AUROC & AP & bAcc & $F_1$ & Prec. & Sens. & Spec. \\
\midrule
\endhead
\bottomrule
\endfoot
5 & Logistic & Raw-26 & 156000 & 0.448 & 0.536 & 0.500 & 0.417 & 0.500 & 0.357 & 0.643 \\
5 & Logistic & Raw-26 + gait & 156008 & 0.441 & 0.533 & 0.488 & 0.411 & 0.484 & 0.357 & 0.619 \\
5 & Logistic & Compact-12 & 12 & 0.507 & 0.498 & 0.464 & 0.416 & 0.457 & 0.381 & 0.548 \\
5 & Logistic & Full-174 & 174 & 0.513 & 0.502 & 0.512 & 0.438 & 0.516 & 0.381 & 0.643 \\
5 & RBF SVM & Raw-26 & 156000 & 0.385 & 0.442 & 0.452 & 0.343 & 0.429 & 0.286 & 0.619 \\
5 & RBF SVM & Raw-26 + gait & 156008 & 0.385 & 0.442 & 0.440 & 0.338 & 0.414 & 0.286 & 0.595 \\
5 & RBF SVM & Compact-12 & 12 & 0.423 & 0.492 & 0.440 & 0.460 & 0.444 & 0.476 & 0.405 \\
5 & RBF SVM & Full-174 & 174 & 0.545 & 0.537 & 0.524 & 0.487 & 0.528 & 0.452 & 0.595 \\
\end{longtable}

\subsubsection{90-second history}
\begin{longtable}{@{\extracolsep{\fill}}rllrrrrrrrr@{}}
\caption{All held-out results for a 90-s history, ordered by lead.} \\
\toprule
Lead & Classifier & Input & Width & AUROC & AP & bAcc & $F_1$ & Prec. & Sens. & Spec. \\
\midrule
\endfirsthead
\toprule
Lead & Classifier & Input & Width & AUROC & AP & bAcc & $F_1$ & Prec. & Sens. & Spec. \\
\midrule
\endhead
\bottomrule
\endfoot
5 & Logistic & Raw-26 & 234000 & 0.454 & 0.503 & 0.500 & 0.432 & 0.500 & 0.381 & 0.619 \\
5 & Logistic & Raw-26 + gait & 234008 & 0.455 & 0.512 & 0.500 & 0.432 & 0.500 & 0.381 & 0.619 \\
5 & Logistic & Compact-12 & 12 & 0.563 & 0.501 & 0.571 & 0.591 & 0.565 & 0.619 & 0.524 \\
5 & Logistic & Full-174 & 174 & 0.625 & 0.624 & 0.631 & 0.575 & 0.677 & 0.500 & 0.762 \\
5 & RBF SVM & Raw-26 & 234000 & 0.447 & 0.465 & 0.488 & 0.295 & 0.474 & 0.214 & 0.762 \\
5 & RBF SVM & Raw-26 + gait & 234008 & 0.447 & 0.465 & 0.488 & 0.295 & 0.474 & 0.214 & 0.762 \\
5 & RBF SVM & Compact-12 & 12 & 0.535 & 0.492 & 0.524 & 0.535 & 0.523 & 0.548 & 0.500 \\
5 & RBF SVM & Full-174 & 174 & 0.605 & 0.583 & 0.524 & 0.444 & 0.533 & 0.381 & 0.667 \\
\end{longtable}

\subsection{Paired changes at each timing}
Deltas are candidate minus reference. Intervals are the 2.5th and 97.5th percentiles of
2,000 paired participant-block resamples of the held-out scores. The intervals do not
incorporate model refitting or selection across settings.

\begin{longtable}{@{\extracolsep{\fill}}rrlrrrr@{}}
\caption{Raw-26 + gait minus Raw-26.} \\
\toprule
History & Lead & Classifier & $\Delta$ AUROC [95\% CI] & $\Delta$ AP [95\% CI] & $\Delta$ bAcc & $\Delta F_1$ \\
\midrule
\endfirsthead
\toprule
History & Lead & Classifier & $\Delta$ AUROC [95\% CI] & $\Delta$ AP [95\% CI] & $\Delta$ bAcc & $\Delta F_1$ \\
\midrule
\endhead
\bottomrule
\endfoot
5 & 5 & Logistic & $-0.0011$ [$-0.0100$, $+0.0023$] & $-0.0004$ [$-0.0038$, $+0.0010$] & $+0.0119$ & $+0.0049$ \\
5 & 5 & RBF SVM & $-0.0006$ [$-0.0020$, $+0.0000$] & $-0.0006$ [$-0.0017$, $+0.0000$] & $+0.0000$ & $+0.0000$ \\
5 & 5 & Forest & $+0.0312$ [$-0.0488$, $+0.1020$] & $+0.0153$ [$-0.0684$, $+0.0731$] & $+0.0000$ & $-0.0348$ \\
5 & 10 & Logistic & $+0.0000$ [$+0.0000$, $+0.0000$] & $+0.0000$ [$+0.0000$, $+0.0000$] & $+0.0000$ & $+0.0000$ \\
5 & 10 & RBF SVM & $+0.0006$ [$+0.0000$, $+0.0011$] & $+0.0003$ [$-0.0004$, $+0.0008$] & $+0.0000$ & $+0.0000$ \\
5 & 10 & Forest & $-0.0499$ [$-0.0817$, $-0.0281$] & $-0.0199$ [$-0.0382$, $-0.0098$] & $-0.0357$ & $-0.0523$ \\
5 & 15 & Logistic & $-0.0011$ [$-0.0083$, $+0.0000$] & $-0.0006$ [$-0.0029$, $+0.0000$] & $+0.0119$ & $+0.0057$ \\
5 & 15 & RBF SVM & $-0.0006$ [$-0.0011$, $+0.0000$] & $-0.0002$ [$-0.0003$, $+0.0000$] & $+0.0000$ & $+0.0000$ \\
\end{longtable}

\begin{longtable}{@{\extracolsep{\fill}}rrlrrrr@{}}
\caption{Compact-12 minus Full-174.} \\
\toprule
History & Lead & Classifier & $\Delta$ AUROC [95\% CI] & $\Delta$ AP [95\% CI] & $\Delta$ bAcc & $\Delta F_1$ \\
\midrule
\endfirsthead
\toprule
History & Lead & Classifier & $\Delta$ AUROC [95\% CI] & $\Delta$ AP [95\% CI] & $\Delta$ bAcc & $\Delta F_1$ \\
\midrule
\endhead
\bottomrule
\endfoot
5 & 5 & Logistic & $+0.1831$ [$-0.0178$, $+0.3221$] & $+0.0927$ [$-0.0234$, $+0.2051$] & $+0.2024$ & $+0.2300$ \\
5 & 5 & RBF SVM & $+0.1241$ [$-0.0826$, $+0.2439$] & $+0.0961$ [$-0.0656$, $+0.1866$] & $+0.1071$ & $+0.0758$ \\
5 & 5 & Forest & $+0.0210$ [$-0.1011$, $+0.0784$] & $+0.0309$ [$-0.0733$, $+0.1420$] & $+0.0000$ & $+0.0000$ \\
5 & 10 & Logistic & $+0.1151$ [$+0.0205$, $+0.1870$] & $+0.0667$ [$-0.0125$, $+0.1309$] & $+0.1190$ & $+0.2629$ \\
5 & 10 & RBF SVM & $+0.1553$ [$+0.0293$, $+0.2587$] & $+0.1123$ [$-0.0794$, $+0.2242$] & $+0.0952$ & $+0.1880$ \\
5 & 10 & Forest & $+0.0442$ [$-0.0609$, $+0.1170$] & $+0.0264$ [$-0.0369$, $+0.1074$] & $+0.0595$ & $+0.0587$ \\
5 & 15 & Logistic & $-0.0255$ [$-0.1571$, $+0.1219$] & $+0.0075$ [$-0.0383$, $+0.0538$] & $-0.0595$ & $-0.0364$ \\
5 & 15 & RBF SVM & $+0.0380$ [$-0.0452$, $+0.1030$] & $+0.0485$ [$-0.0358$, $+0.1415$] & $-0.0714$ & $+0.0119$ \\
\end{longtable}

\subsection{Gait availability and cutoff audit}
Each row describes 84 windows and 672 nominal gait cells. All windows were kept for each
classifier. Windows with all eight gait values absent contributed imputed values in the
augmented model. Right-edge interpolation was corrected where it reached the cutoff,
and the corresponding gait inputs were recomputed with the same extractor.

\begin{longtable}{@{\extracolsep{\fill}}rrrrrrrr@{}}
\caption{Gait coverage and corrected windows at each setting.} \\
\toprule
History & Lead & Windows & Observed cells & Missing cells & All missing & Complete & Corrected \\
\midrule
\endfirsthead
\toprule
History & Lead & Windows & Observed cells & Missing cells & All missing & Complete & Corrected \\
\midrule
\endhead
\bottomrule
\endfoot
5 & 5 & 84 & 275 & 59.1\% & 28 & 23 & 7 \\
5 & 10 & 84 & 115 & 82.9\% & 50 & 6 & 2 \\
5 & 15 & 84 & 61 & 90.9\% & 68 & 3 & 2 \\
5 & 20 & 84 & 57 & 91.5\% & 68 & 2 & 5 \\
5 & 25 & 84 & 101 & 85.0\% & 63 & 8 & 3 \\
5 & 30 & 84 & 113 & 83.2\% & 60 & 11 & 4 \\
15 & 5 & 84 & 427 & 36.5\% & 20 & 41 & 7 \\
15 & 10 & 84 & 248 & 63.1\% & 34 & 16 & 2 \\
15 & 15 & 84 & 207 & 69.2\% & 46 & 20 & 2 \\
15 & 20 & 84 & 246 & 63.4\% & 47 & 25 & 5 \\
15 & 25 & 84 & 270 & 59.8\% & 46 & 28 & 3 \\
15 & 30 & 84 & 264 & 60.7\% & 47 & 29 & 4 \\
30 & 5 & 84 & 522 & 22.3\% & 10 & 56 & 7 \\
30 & 10 & 84 & 407 & 39.4\% & 24 & 41 & 2 \\
30 & 15 & 84 & 347 & 48.4\% & 36 & 38 & 2 \\
30 & 20 & 84 & 339 & 49.6\% & 38 & 38 & 5 \\
30 & 25 & 84 & 336 & 50.0\% & 37 & 36 & 3 \\
30 & 30 & 84 & 339 & 49.6\% & 37 & 33 & 4 \\
60 & 5 & 84 & 560 & 16.7\% & 8 & 64 & 7 \\
60 & 10 & 84 & 488 & 27.4\% & 18 & 53 & 2 \\
60 & 15 & 84 & 454 & 32.4\% & 25 & 50 & 2 \\
60 & 20 & 84 & 466 & 30.7\% & 22 & 53 & 5 \\
60 & 25 & 84 & 472 & 29.8\% & 21 & 52 & 3 \\
60 & 30 & 84 & 471 & 29.9\% & 22 & 52 & 4 \\
90 & 5 & 84 & 605 & 10.0\% & 5 & 70 & 7 \\
90 & 10 & 84 & 547 & 18.6\% & 10 & 62 & 2 \\
90 & 15 & 84 & 547 & 18.6\% & 14 & 62 & 2 \\
90 & 20 & 84 & 542 & 19.3\% & 14 & 63 & 5 \\
90 & 25 & 84 & 536 & 20.2\% & 14 & 63 & 3 \\
90 & 30 & 84 & 541 & 19.5\% & 13 & 61 & 4 \\
\end{longtable}

\subsection{Input-group permutation}
At a 30-s history and 10-s lead, each group was shuffled among held-out windows within
participant 100 times. Positive values are mean decreases from the unpermuted score.
Observed gives the number of windows with the gait value available before imputation.

\begin{longtable}{@{\extracolsep{\fill}}lrrrr@{}}
\caption{All 34 input-group contributions in the Raw-26 + gait logistic model.} \\
\toprule
Input group & Width & Observed & $\Delta$ AUROC & $\Delta$ AP \\
\midrule
\endfirsthead
\toprule
Input group & Width & Observed & $\Delta$ AUROC & $\Delta$ AP \\
\midrule
\endhead
\bottomrule
\endfoot
\texttt{L\_xl\_x} & 3000 & 84 & $-0.0025$ & $-0.0052$ \\
\texttt{L\_xl\_y} & 3000 & 84 & $+0.0000$ & $-0.0037$ \\
\texttt{L\_xl\_z} & 3000 & 84 & $-0.0036$ & $-0.0031$ \\
\texttt{L\_omega\_x} & 3000 & 84 & $+0.0072$ & $-0.0009$ \\
\texttt{L\_omega\_y} & 3000 & 84 & $+0.0032$ & $+0.0012$ \\
\texttt{L\_omega\_z} & 3000 & 84 & $-0.0012$ & $-0.0045$ \\
\texttt{L\_mag\_x} & 3000 & 84 & $+0.0006$ & $+0.0102$ \\
\texttt{L\_mag\_y} & 3000 & 84 & $-0.0155$ & $-0.0184$ \\
\end{longtable}
\endgroup

\end{document}